\documentclass[journal]{IEEEtran}

\usepackage{amsmath}    
\usepackage{amssymb}    
\usepackage{amsfonts}   
\usepackage{bm}         
\usepackage{mathrsfs}   

\usepackage{algorithm}
\usepackage{algpseudocode}

\usepackage{CJKutf8}

\usepackage{booktabs}

\usepackage{etoolbox}

\usepackage{tabularx}

\usepackage{graphicx}   
\usepackage{epstopdf}   
\usepackage{float}      
\usepackage{tikz}       
\usetikzlibrary{positioning, fit, calc, shapes.geometric, arrows.meta}

\usepackage[caption=false,font=footnotesize]{subfig}   

\usepackage{booktabs}   
\usepackage{multirow}   

\usepackage{times}      
\usepackage{indentfirst}
\usepackage{color}      

\usepackage{cite}       
\usepackage{enumerate}  

\usepackage{amsthm}

\newtheorem{remark}{Remark}

\newtheorem{proposition}{Proposition}

\newcommand{\TIV}[2]{$#1\pm#2$}
\newcommand{\TIB}[2]{$\mathbf{#1}\boldsymbol{\pm}\mathbf{#2}$}

\usepackage[
    colorlinks=false,       
    pdfborder={0 0 1},      
    citebordercolor={0 1 0},
    linkbordercolor={1 0 0},
    urlbordercolor={0 0 1}  
]{hyperref}

\makeatletter
\patchcmd{\@makecaption}
  {{\normalfont\footnotesize #1}\\{\normalfont\footnotesize\scshape #2}}
  {{\normalfont\footnotesize #1.\nobreakspace\nobreakspace\scshape #2}}
  {\typeout{IEEE table caption patch applied successfully}}
  {\typeout{IEEE table caption patch FAILED}}
\makeatother

\begin{document}

\title{\fontsize{21}{24}\selectfont
Beyond Similarity: Predictive Evidence Borrowing
for Topic Modeling of Short Transport Feedback Posts}

\author{Fatima Ashraf, Muhammad Ayub Sabir, Jiaxin Deng, and
Junbiao Pang\textsuperscript{*}%
\thanks{\textsuperscript{*}Corresponding author. E-mail:
\href{mailto:junbiao_pang@bjut.edu.cn}{junbiao\_pang@bjut.edu.cn}.}%
\thanks{The authors are with the Faculty of Information Technology,
Beijing University of Technology, Beijing 100124, China.}}
\maketitle

\begin{abstract}
Small collections of short transport posts provide few examples of words occurring together. Borrowing words from similar posts can add context but may introduce unrelated service concerns. We propose the Predictive Evidence Borrowing Rule (PEBR) to screen donor groups before topic learning by testing whether
they help predict the receiving post's own words. A fixed encoder retrieves candidates from visible words in several masked views. In each view, a fixed predictor trained on other original posts estimates word probabilities from the visible text with and without borrowing. The view score rewards increases in average log probability for hidden words and penalizes decreases for visible words. PEBR averages the view scores and applies an extra penalty to negative scores. Starting from no borrowing, it adds a donor only if the group score improves by more than a preset margin. A cap limits total borrowed weight. Under the fixed predictor, we prove that admitted borrowing increases the mean log probability of the post's retained words across the selection views. Experiments cover two transport collections. On the primary corpus at 12 topics, mean normalized pointwise mutual information for nonnegative matrix factorization (NMF) rises from 0.0395 without borrowing to 0.0564 with PEBR. In the same setting, PEBR improves mean coherence over similarity-based sharing within NMF and the neural topic model ProdLDA, with realized transfer weight and contributing donor count matched for each post. These comparisons show that donor choice can improve topic coherence with each learner's architecture and training settings held fixed.
\end{abstract}


\section{Introduction}
\label{sec:introduction}

Short social-media posts record transport-service concerns such as delays, fares, and vehicle conditions \cite{alsahar2024using,pullanikkat2025hear}. Topic modeling can help analysts identify recurring service needs in these posts~\cite{zhang2026exploring}. However, a small collection of short posts gives a topic model few examples of which words tend to occur together \cite{wu2022mitigating,akash2024enhancing,doi2024topic}.

Methods such as kNNTM use information from similar posts to provide additional context~\cite{lin2024combating}. However, similarity alone does not show whether that context will help a particular post. For example, two transport complaints contain the excerpts ``driver asked for more fare'' and ``driver asked me to cancel the trip''~\cite{pullanikkat2024utilizing}. The shared words \emph{driver} and \emph{asked} make the posts plausible neighbors, but borrowing from the cancellation complaint could introduce a different concern into the fare complaint. The central challenge is to decide whether a post should borrow additional words and, if so, which group of posts should supply them within a fixed borrowing limit.

We propose the \emph{Predictive Evidence Borrowing Rule} (PEBR) to select which posts supply words before topic learning. PEBR tests what each proposed donor mixture adds by comparing prediction of the receiving post's own words with and without borrowing. For each eligible post, we create several masked views by randomly choosing distinct words and temporarily hiding all their occurrences. A fixed text encoder uses the words still visible to retrieve candidate posts. The hidden words remain known prediction targets. For illustration, ``driver demanded extra fare'' could yield one view with ``demanded fare'' visible and ``driver extra'' hidden, and another with ``driver demanded'' visible and ``extra fare'' hidden. 

In the first view, \emph{fare} can help retrieve fare-related posts. In the second, \emph{fare} is hidden for the prediction test, so retrieval relies on \emph{driver demanded} and may return a post about a driver asking for quiet. These views supply candidates for one borrowing decision about the original post.

We fit a preliminary word predictor based on nonnegative matrix factorization (NMF)~\cite{lee1999learning} using a subset of the original posts that excludes the post being assessed. For each view, the same fixed predictor assigns probabilities to vocabulary words from two inputs. The first contains the visible post's word frequencies alone. The second mixes them with frequencies from the proposed donors retrieved in that view. Both inputs are scored on the same hidden and visible words from the original post.

The hidden-word gain is the average log probability with borrowing minus that without borrowing. PEBR deducts a cost if borrowing lowers the visible words' average log probability. The gain and cost are weighted by their respective shares of word occurrences in the post. Positive visible-word gains earn no additional reward.

PEBR averages the scores across all views and applies an extra penalty to negative scores. If the post about quiet is tested alone at the first step and only the \emph{driver demanded} view retrieves it, all other views contribute zero. The candidate can still qualify if its average score across all views exceeds the first-step margin Section~\ref{subsec:borrowing_rule}).

PEBR starts with no borrowing and tests each candidate together with the selected donors. Adding a donor changes how the borrowing weight is shared, so PEBR scores the resulting mixture as a whole. It accepts the best addition only if the group score improves by more than a preset margin. Selection stops when no addition qualifies or the donor limit is reached. If none qualifies initially, the post borrows nothing. A fixed cap limits total borrowed weight. 

After selection, we repeat retrieval using the full post and borrow only from selected donors found in this search. Assessment and final transfer use the same mixing rule. In the main implementation, we fit a new NMF topic model to the supplemented representations, separately from the preliminary predictor. With the learned topics fixed, each post's memberships are inferred from its original words.

The main contributions are as follows:

\begin{enumerate}

    \item We introduce PEBR to select word evidence from unlabelled
    posts by its predictive value for each receiving post
    before topic learning. We prove that, under the fixed
    predictor, admitted borrowing increases the average log
    probability of retained words across selection views
    relative to no borrowing. We also prove that the realized
    donor weight bounds the total variation distance between
    original and supplemented normalized word-frequency
    distributions.

    \item We show that predictive donor selection can improve topic coherence with borrowing quantity and final learner capacity held fixed. On the primary transport corpus, PEBR yields higher mean scores on both coherence measures than similarity-based sharing within NMF and ProdLDA~\cite{srivastava2017autoencoding}. The comparisons match each post's realized transfer weight and contributing donor count and hold each learner's architecture and training settings fixed.

\end{enumerate}

\section{Related Work}
\label{sec:related_work}

\subsection{Transport-Service Analysis from Social Media}
\label{subsec:transport_social_media}

Social-media posts complement conventional passenger feedback by describing particular service experiences. Al-Sahar et al.~\cite{alsahar2024using} compared Twitter sentiment before and after a transit service change with measured on-time performance, connecting passenger perceptions to an operational indicator. Etu et al.~\cite{etu2025learning} used thematic analysis to examine passenger experiences, highlighting interactions with other riders and staff alongside concerns about transit operations. These studies show why analysis of transport posts should retain the service context underlying an expressed opinion.

Other work organizes this evidence into complaint categories, topics or summaries. Pullanikkat et al.~\cite{pullanikkat2024utilizing} developed a multi-label transport-grievance dataset and evaluated classifiers for specific complaint categories. Zhang et al.~\cite{zhang2026exploring} used topic modeling to identify bus-service demand themes in social-media comments. Hear the Commute~\cite{pullanikkat2025hear} used generative language models to summarize transportation grievances. These approaches organize passenger reports at different levels. Our study focuses on learning topics from short transport posts, where individual reports often provide little context. We use excerpts from the original posts to interpret the service concerns represented by the learned topics.

\subsection{Context Enrichment for Short-Text Topic Modeling}
\label{subsec:short_text_context}

Short-text topic models address limited word co-occurrence in different ways. BTM~\cite{yan2013biterm} models word pairs across the corpus. Other approaches use document neighbors, global clustering or generated context. kNNTM~\cite{lin2024combating} augments reconstruction targets with neighbors selected using word-level and topic-level similarity. GloCOM~\cite{nguyen2025glocom} constructs global contexts from embedding-based document clusters and uses them to augment reconstruction. EnCOT~\cite{vu2025topic} uses optimal transport to align document representations with global clusters and those clusters with topics. GLSTM~\cite{nguyen2026global} combines global and local context
in topic inference and reconstruction. Akash and Chang~\cite{akash2024enhancing} use language-model context expansion and prefix tuning within a variational topic-modeling framework.

Selecting neighbors by similarity leaves open whether their words help predict the receiving post's own words. PEBR introduces a separate predictive admission step between retrieval and topic fitting. It tests proposed donor mixtures against no borrowing using the post's own words. If no addition clears the admission margin at the first step, the post retains its original representation.

\subsection{Predictive Retrieval and Evidence Selection}
\label{subsec:predictive_evidence_selection}

REALM~\cite{guu2020realm} and Uplift-RAG~\cite{qu2025uplift} assess retrieved evidence by comparing prediction or generation with and without retrieved documents. PEBR uses the same type of comparison before topic fitting, with the visible post alone as its predictive baseline. Atlas~\cite{izacard2023atlas} studies leave-one-out document contributions, while SCARLet~\cite{xu2025training} uses passage perturbations to account for interactions within retrieved sets. These approaches evaluate passages used as context for language-model prediction or generation. PEBR instead evaluates each proposed donor group as a complete mixture of word frequencies, using the same mixing rule for assessment and final transfer. REPLUG~\cite{shi2024replug} trains a retriever using feedback from a frozen language model, while Self-RAG~\cite{asai2024selfrag} uses learned reflection tokens to control retrieval and assess responses. PEBR uses a fixed word predictor to decide which donor additions to accept for each post. Its score rewards hidden-word gains and penalizes poorer average visible-word prediction and negative view scores. A fixed cap limits total donor weight.

\section{Methodology}

\subsection{Problem Formulation}
\label{subsec:problem_formulation}

Let $\mathcal D=\{d_i\}_{i=1}^{N}$ be the prepared collection of short transport posts, and let $\mathcal V=\{w_1,\ldots,w_V\}$ be its retained vocabulary. Post $d_i$ is represented by a word-count row $\mathbf x_i\in\mathbb N_0^V$, where $x_{iv}$ counts occurrences of word $w_v$. Let $n_i$ be its total number of retained word occurrences. For $n_i>0$, the normalized representation $\mathbf p_i=\mathbf x_i/n_i$ gives the relative frequency of each word. Normalization makes evidence contributions comparable across posts of different lengths. For $n_i=0$, set $\mathbf p_i=\mathbf0$; such posts neither receive nor supply borrowed evidence.

A post considered for additional evidence is a \emph{receiver}; a post supplying that evidence is a \emph{donor}. PEBR determines which donor group, if any, may supplement each receiver, subject to a donor-count limit and a fixed offered borrowing cap. Each proposed group is assessed against the same receiver without borrowing. The assessment considers prediction gains for words temporarily hidden from the receiver's input, while accounting for losses in average prediction of the words left visible. No borrowing remains an explicit choice.

For a specified topic count $K$, NMF~\cite{lee1999learning} learns a shared nonnegative topic--word matrix $\mathbf H\in\mathbb R_{\geq0}^{K\times V}$ from the supplemented representations. Entry $H_{kv}$ gives the weight of word $w_v$ in topic $k$. With this dictionary fixed, memberships are inferred from each original post's own observed words, forming
$\mathbf W\in\mathbb R_{\geq0}^{N\times K}$. Entry $W_{ik}$ is a nonnegative weight measuring the association of post $d_i$ with topic $k$. Multiple positive memberships allow a post to express several topics. Both evidence selection and topic learning use unlabeled post text.

\subsection{Candidate Donor Construction}
\label{subsec:representation_retrieval}

A short post can omit words that would clarify its topic. Potential donors provide additional context, but semantic similarity alone cannot establish whether their content is useful to that receiver. We therefore use retrieval to propose candidate donors and reserve the borrowing decision for PEBR in Section~\ref{subsec:borrowing_rule}.

Exact normalized duplicates are represented once, with their original source mappings retained. Near-duplicate posts are grouped into text families, and whole families are assigned to $Q$ fixed folds without using labels. Let $f(i)$ denote the fold containing post $i$. An eligible donor must contain retained words and belong to neither the receiver's family nor its fold. These restrictions exclude copies of the receiver and use the same fold boundary as the predictive reference described in Section~\ref{subsec:borrowing_rule}. Preparation and family construction are specified in Supplementary Section~S2.

To assess whether borrowing helps recover missing content, we construct $M$ partial versions, called masked views, for each receiver with at least four distinct retained word types. In each view, half the types are randomly kept visible, rounding down, and the rest are hidden. Every occurrence of a hidden type is removed from the encoder query, preserving the order of the remaining text. The hidden words are retained separately for predictive assessment. Each view therefore contains at least two visible and two hidden types. Receivers with fewer than four types remain unaugmented, although nonempty posts may still serve as donors.

For view $m$, let $\mathbf h_i^{(m)}$ record the hidden word counts and let $t_i^{(m)}$ be their total number of word
occurrences. The normalized visible representation is $\mathbf v_i^{(m)} =(\mathbf x_i-\mathbf h_i^{(m)})/(n_i-t_i^{(m)})$. It gives the relative frequencies of visible words, with zero entries for hidden types. These quantities allow the rule to assess prediction changes separately on the hidden and visible parts of the receiver.

A pretrained text encoder, whose parameters remain fixed, embeds each visible query and the original donor posts. Cosine similarity retrieves up to $L$ eligible donors, with ties resolved by fixed source order. Let $\mathcal C_i^{(m)}$ denote the retrieved donor list for view $m$. The combined candidate pool is $\mathcal C_i=\bigcup_{m=1}^{M}\mathcal C_i^{(m)}$, allowing different partial views to propose different donors. The separate lists are also retained: a donor can contribute to a view only if that view retrieved it. Candidate construction thus supplies PEBR with the visible and hidden word representations, the combined candidate pool and each donor's availability across views.

\subsection{Predictive Evidence Borrowing Rule (PEBR)}
\label{subsec:borrowing_rule}

PEBR assesses whether candidate donors provide useful additional evidence for a receiver. Its principle is to admit a complete donor group only when its predictive utility improves on the receiver alone, while limiting the transferred weight. The hidden words provide receiver-specific targets for assessing missing context; the visible words allow the assessment to account for prediction losses on evidence already observed.

Let $S\subseteq\mathcal C_i$ denote a proposed group of donor indices for receiver $i$, with $|S|$ its number of donors. We require $|S|\leq\kappa$, where $\kappa$ is a positive integer. Every nonempty group is assessed at the same fixed offered weight $0<\beta_{\max}<1$, giving the action $a=(S,\beta_{\max})$. The action $a_0=(\varnothing,0)$ represents no borrowing.

For a nonempty action, each donor in the proposed group is offered an equal share $\beta_{\max}/|S|$. In a particular view, only group members retrieved by that view can contribute. An unavailable donor's share remains with the receiver. To express this operation, let $\mathbf u$ be the receiver's normalized word representation and let $\mathcal C$ contain
the available donor indices. The realized donor weight $\alpha$ and resulting mixture
$\mathcal M$ are
\begin{equation}
    \begin{aligned}
    \alpha(a,\mathcal C)
       &=\frac{\beta_{\max}}{|S|}|S\cap\mathcal C|,\\
    \mathcal M(\mathbf u;a,\mathcal C)
       &=(1-\alpha(a,\mathcal C))\mathbf u +\frac{\beta_{\max}}{|S|}
          \sum_{j\in S\cap\mathcal C}\mathbf p_j.
    \end{aligned}
    \label{eq:evidence_mixing}
\end{equation}
Here $\mathbf p_j$ is donor $j$'s complete normalized word-count representation, and $S\cap\mathcal C$ identifies the available members of the proposed group. For no borrowing, set $\alpha(a_0,\mathcal C)=0$ and $\mathcal M(\mathbf u;a_0,\mathcal C)=\mathbf u$. This operation is used both to assess proposed groups and to supplement full receivers after selection.

To compare predictions, we use a fixed NMF-based word predictor. For each fold $f$, a $K$-topic dictionary is fitted to
unit-$\ell_2$-normalized TF--IDF representations of original posts outside that fold. Its IDF weights and strictly positive unigram prior are estimated from the same fitting posts. The predictor uses the learned word associations to assign probabilities to words absent from its input. Reconstruction, normalization and smoothing produce strictly positive word probabilities. We denote this predictor by $\mathcal P_f$; its construction is specified in Supplementary Section~S2. It remains fixed throughout donor selection.

For view $m$, the proposed mixture is $\mathbf r_i^{(m)}(a) =\mathcal M(\mathbf v_i^{(m)};a,\mathcal C_i^{(m)})$. Applying the predictor gives $\mathbf q_i^{(m)}(a) =\mathcal P_{f(i)}(\mathbf r_i^{(m)}(a))$. The no-borrowing prediction is $\mathbf b_i^{(m)} =\mathcal P_{f(i)}(\mathbf v_i^{(m)})$. Thus, the same fixed predictor evaluates the visible receiver alone and its proposed mixture.

For each vocabulary word, the natural logarithm of the ratio of its probabilities with and without borrowing measures that change. It is positive when borrowing raises the word's probability and negative when borrowing lowers it. Averaging over the hidden and visible word occurrences gives
\begin{equation}
    \begin{aligned}
    \Delta_{H,i}^{(m)}(a)
       &=\frac{1}{t_i^{(m)}}\sum_{v=1}^{V}h_{iv}^{(m)}
           \log\frac{q_{iv}^{(m)}(a)}{b_{iv}^{(m)}},\\
    \Delta_{V,i}^{(m)}(a)
       &=\sum_{v=1}^{V}v_{iv}^{(m)}
           \log\frac{q_{iv}^{(m)}(a)}{b_{iv}^{(m)}}.
    \end{aligned}
    \label{eq:predictive_gain}
\end{equation}
The subscripts $H$ and $V$ denote the hidden and visible parts. Here $q_{iv}^{(m)}(a)$ and $b_{iv}^{(m)}$ are the probabilities assigned to word $w_v$ with and without borrowing; $h_{iv}^{(m)}$ is its hidden count, and $v_{iv}^{(m)}$ is its relative frequency among the visible words. The hidden counts are divided by their total $t_i^{(m)}$; the visible frequencies already sum to one. Both gains therefore measure changes in average log probability per word occurrence in the corresponding part of the receiver.

The reward comes from predicting hidden words better. A decrease in average visible-word prediction incurs a cost; a positive visible-word gain supplies no additional reward. Within a view, this prevents better prediction of already visible words from compensating for poorer prediction of hidden words. To place both parts on a common scale, weight them by their shares of the receiver's word occurrences. Let $\nu_i^{(m)}=t_i^{(m)}/n_i$ be the hidden share. This share need not equal one half because word types can occur different numbers of times. The resulting view score is
\begin{equation}
    G_i^{(m)}(a)
       =\nu_i^{(m)}\Delta_{H,i}^{(m)}(a)
       -(1-\nu_i^{(m)})
          [-\Delta_{V,i}^{(m)}(a)]_+,
    \label{eq:receiver_preserving_score}
\end{equation}
where $[x]_+=\max\{x,0\}$.

A group can help some views and harm others. We average its view scores and impose an additional cost on negative scores, controlled by $\lambda\geq0$:
\begin{equation}
    J_i(a)
       =\frac1M\sum_{m=1}^{M}G_i^{(m)}(a)
       -\frac{\lambda}{M}
          \sum_{m=1}^{M}[-G_i^{(m)}(a)]_+.
    \label{eq:borrowing_utility}
\end{equation}
The visible-word cost is already included in each view score. The parameter $\lambda$ controls the additional penalty for negative combined scores. For $\lambda=1$, a negative view score counts twice as heavily as an equally large positive score. A view with no available selected donors has score zero and remains in the average. No borrowing has $J_i(a_0)=0$. Thus, $J_i(a)$ measures the proposed donor mixture's penalized predictive value for receiver $i$ relative to no borrowing under the fixed predictor.

The selection objective is to maximize this utility within the donor-count and borrowing limits, including no borrowing
as an available action. PEBR pursues this objective through greedy forward search. All utilities use no borrowing as the predictive reference, but each forward addition must improve on the current action. Starting from $a_0$, the search evaluates every possible addition of one unselected candidate donor. Each proposal is assessed as a complete mixture, since adding a donor changes the equal shares of all group members. Let $\widehat a$ be the preferred extension under the numerical tie convention in Algorithm~\ref{alg:borrowing_rule}. For a positive admission margin $\delta$, replace the current action $a$ only when
\begin{equation}
    J_i(\widehat a)>J_i(a)+\delta.
    \label{eq:admission_rule}
\end{equation}
Otherwise, retain the current action and stop. Search also stops when $\kappa$ donors have been selected or no candidates remain.

The returned action is $a_i=(S_i,\beta_i)$, where $S_i$ is the selected donor set and $\beta_i=\beta_{\max}$ for a nonempty group and zero otherwise. Algorithm~\ref{alg:borrowing_rule} gives the procedure, where $S(a)$ denotes the donor set of action $a$. The selected action is subsequently applied to the full receiver in Section~\ref{subsec:topic_learning}.

\noindent\textbf{When one view can clear the admission margin.}
At the first step, $J_i(a_0)=0$. Suppose donor $j$ is tested alone as $a=(\{j\},\beta_{\max})$ and is retrieved in only one of the $M$ views. Let $g=G_i^{(m)}(a)>0$ be that view's score, including the visible-word cost. All other view scores are zero, so the downside term in \eqref{eq:borrowing_utility} is zero and $J_i(a)=g/M$. The first-step test in \eqref{eq:admission_rule} is therefore $g/M>\delta$, equivalently $g>M\delta$. The search still compares this proposal with the other candidate additions.

\noindent\textbf{What admission guarantees.}
The margin test determines which proposals can be accepted. We now state what an accepted group improves under the fixed predictor.

In a valid masked view, $0<t_i^{(m)}<n_i$. Let $\Gamma_i^{(m)}(a)$ denote the mean log-probability gain over all retained tokens of receiver $i$. The hidden and visible counts partition the original counts, so $\mathbf x_i=\mathbf h_i^{(m)}+ (n_i-t_i^{(m)})\mathbf v_i^{(m)}$. By \eqref{eq:predictive_gain},
\begin{equation}
    \begin{aligned}
    \Gamma_i^{(m)}(a)
       &=\frac{1}{n_i}\sum_{v=1}^{V}x_{iv}
          \log\frac{q_{iv}^{(m)}(a)}{b_{iv}^{(m)}}\\
       &=\nu_i^{(m)}\Delta_{H,i}^{(m)}(a)
          +(1-\nu_i^{(m)})\Delta_{V,i}^{(m)}(a).
    \end{aligned}
    \label{eq:retained_word_gain}
\end{equation}
Let $\overline\Gamma_i(a)$ and $\overline G_i(a)$ denote the means of $\Gamma_i^{(m)}(a)$ and $G_i^{(m)}(a)$ across the $M$ selection views. Write $D_i(a)=M^{-1}\sum_{m=1}^{M}[-G_i^{(m)}(a)]_+$ for the average downside across all \(M\) selection views, with nonnegative scores contributing zero. The downside penalty in \eqref{eq:borrowing_utility} is $\lambda D_i(a)$.

\begin{proposition}[Predictive surplus on the selection views]
\label{prop:predictive_surplus}
Fix a receiver with $M\geq1$ valid masked views and a fixed predictor that assigns strictly positive word probabilities. If Algorithm~\ref{alg:borrowing_rule}, with $\delta>0$ and $\lambda\geq0$, returns $a_i=(S_i,\beta_i)$ with $S_i\ne\varnothing$, then
\begin{equation}
    \begin{aligned}
    \overline\Gamma_i(a_i)&\geq\overline G_i(a_i)>\lambda D_i(a_i)+|S_i|\delta
         \geq\delta>0.
    \end{aligned}
    \label{eq:empirical_surplus}
\end{equation}
\end{proposition}

The proof of Proposition~1 is provided in Supplementary Section~S1.1.

\begin{remark}[Scope of the guarantee]
The guarantee concerns average predictive gain across the selection views under the fixed predictor. Prediction can still worsen in individual views or for individual words. Prediction on separately protected words and final topic coherence are evaluated experimentally.
\end{remark}

\subsection{Evidence Transfer and Topic Learning}
\label{subsec:topic_learning}

After selection, the chosen donor action is applied to the receiver's full observed text. The resulting representations are used to learn shared topics, after which memberships are inferred from each original post's own words.

Retrieve a donor list $\mathcal C_i^{\mathrm{full}}$ using the full receiver text, with the same frozen encoder, list length and eligibility rules. Keep the selected action $a_i$ fixed and apply the mixing operation from \eqref{eq:evidence_mixing}: $\mathbf r_i=\mathcal M(\mathbf p_i;a_i, \mathcal C_i^{\mathrm{full}})$. Only selected donors also retrieved at this stage contribute; newly retrieved posts outside $S_i$ receive no weight. An empty selected set records a no-borrowing decision. If a nonempty selected group has no available members, the availability fallback also leaves the receiver unchanged.

Let $A_i=S_i\cap\mathcal C_i^{\mathrm{full}}$ be the contributing donor set and $\alpha_i=\alpha(a_i,\mathcal C_i^{\mathrm{full}})$ be its realized weight. For probability vectors $\mathbf u$ and $\mathbf v$, the total variation distance is $\operatorname{TV}(\mathbf u,\mathbf v) =\tfrac12\|\mathbf u-\mathbf v\|_1$.

\begin{proposition}[Bounded change in normalized counts]
\label{prop:borrowing_bound}
Let $n_i>0$ and suppose $\mathbf p_j$ is a probability vector for each $j\in A_i$, as required by donor eligibility. Then the supplemented vector $\mathbf r_i=(r_{iv})_{v=1}^{V}$ satisfies

\begin{equation}
    \begin{gathered}
    \mathbf r_i\geq\mathbf0,\qquad
       \sum_{v=1}^{V}r_{iv}=1,\\
    \operatorname{TV}(\mathbf r_i,\mathbf p_i)
       \leq\alpha_i\leq\beta_i\leq\beta_{\max}.
    \end{gathered}
    \label{eq:borrowing_bound}
\end{equation}
\end{proposition}

The proof of Proposition~2 is provided in Supplementary Section~S1.2.

\suppressfloats[t]
\begin{algorithm}[t]
\caption{Selection of a borrowing action using PEBR}
\label{alg:borrowing_rule}
\small
\begin{algorithmic}[1]

\Statex \(\triangleright\) \textbf{III-B: Candidate donor construction (inputs).}
\Require Receiver $i$ and counts $\mathbf x_i$;
$M$ masked views with distributions $\mathbf v_i^{(m)}$,
hidden counts $\mathbf h_i^{(m)}$ and donor lists
$\mathcal C_i^{(m)}$; candidate union $\mathcal C_i$;
fixed predictor $\mathcal P_{f(i)}$;
donor distributions $\{\mathbf p_j\}_{j\in\mathcal C_i}$;
$\beta_{\max},\kappa,\lambda,\delta$.
\Ensure Selected action $a_i=(S_i,\beta_i)$.

\Statex \(\triangleright\) \textbf{III-C. Predictive scoring and selection}
\State $a\gets a_0$; $J_i(a_0)\gets0$.
\If{valid masked views are unavailable or
      $\mathcal C_i=\varnothing$}
    \State \Return $a_0$.
\EndIf

\State Compute hidden token counts $t_i^{(m)}$ and
shares $\nu_i^{(m)}$ for all views.
\State Compute the no-borrowing predictions
$\mathbf b_i^{(m)}$ using $\mathcal P_{f(i)}$
for all views.

\While{$|S(a)|<\kappa$}
    \State $\widehat a\gets a$.
    \For{each $j\in\mathcal C_i\setminus S(a)$ in source order}
        \State $c\gets(S(a)\cup\{j\},\beta_{\max})$.
        \State For every view, form the complete mixture
        using \eqref{eq:evidence_mixing} and predict with
        $\mathcal P_{f(i)}$.
        \State Compute hidden- and visible-word gains,
        view scores and $J_i(c)$ using
        \eqref{eq:predictive_gain}--\eqref{eq:borrowing_utility}.
        \If{$J_i(c)>J_i(\widehat a)+\delta$}
            \State $\widehat a\gets c$.
        \ElsIf{$|J_i(c)-J_i(\widehat a)|\leq\delta$ and
                $J_i(c)>J_i(a)+\delta$}
            \State Set $\widehat a$ to the action with
            lexicographically smaller sorted donor indices.
        \EndIf
    \EndFor
    \If{$J_i(\widehat a)\leq J_i(a)+\delta$}
        \State \textbf{break}.
    \EndIf
    \State $a\gets\widehat a$.
\EndWhile

\Statex \(\triangleright\) \textbf{III-D. Handoff to evidence transfer and topic learning}
\State $a_i\gets a$; \Return $a_i$.
\end{algorithmic}
\end{algorithm}

\begin{remark}[Role of the borrowing cap]
The receiver's own distribution retains mixture weight $1-\alpha_i\geq1-\beta_{\max}$. The realized weight $\alpha_i$ gives a bound for that receiver, and $\beta_{\max}$ gives a common bound across receivers. Both bounds apply to normalized word counts before TF--IDF transformation.
\end{remark}

\noindent\textbf{Topic learning.}
Estimate IDF weights from the original collection and keep them fixed. For both the original distributions $\mathbf p_i$ and the supplemented distributions $\mathbf r_i$, multiply each word's relative frequency by its IDF weight, then normalize the resulting row to unit $\ell_2$ norm. Keep zero rows at zero. Borrowing therefore changes the learning evidence while keeping the document frequencies used for weighting fixed.

With the supplemented TF--IDF rows fixed, fit a $K$-topic NMF using the sum of squared reconstruction errors over nonnegative factors as its objective. The final topic dictionary $\mathbf H$ is learned afresh and is separate from the fold-excluded dictionaries used
for predictive assessment. Then hold $\mathbf H$ fixed and infer each original post's coefficients by fitting its own TF--IDF row as a nonnegative combination of the topic rows, using nonnegative least squares. These original-post coefficients form $\mathbf W$.

For interpretation, express each topic's contribution as its share of the post's reconstructed TF--IDF mass. For topic $k$ and post $i$, multiply the membership weight $W_{ik}$ by the topic's total word weight $\sum_{v=1}^{V}H_{kv}$, then normalize these products across all $K$ topics. Denote the resulting contribution by $\theta_{ik}$. Including the total word weight accounts for the scale
of each topic row. The contributions sum to one when their total is positive; otherwise, all contributions are set to zero.

Transport cases connect these contributions and topic words to unchanged original excerpts and source identifiers. The topic and fit selection rules are specified alongside each analysis. Evidence-decision cases record selected donors, contributing donors and realized transfer weights. Keyword recurrence across final-model seeds is reported where applicable.

\section{Experiments and Results}
\label{sec:experiments}

\subsection{Experimental Setting and Evaluation Protocol}
\label{subsec:experimental_setting}

\noindent\textit{\textbf{Datasets:}}
The English transport-grievance corpus released by Pullanikkat et al.~\cite{pullanikkat2024utilizing}
serves as the primary dataset, while the pooled Chinese transport%
{\renewcommand{\thefootnote}{*}%
\footnote[1]{Code and the Chinese transport dataset:
\url{https://github.com/pangjunbiao/PEBR.git}.}} collection provides an external replication.
The same core experimental protocol is applied to both corpora. The transport-grievance release includes 12 multi-label category indicators. The Chinese collection comprises the Beijing, Shanghai and Xiamen files, containing 812, 588 and 673 records, respectively. Table~\ref{tab:dataset_characteristics} summarizes the source texts before normalization.

\begin{table}[H]
    \centering
    \caption{Characteristics of the source corpora.}
    \label{tab:dataset_characteristics}
    \begingroup
    \footnotesize
    \setlength{\tabcolsep}{2pt}
    \renewcommand{\arraystretch}{1.12}
    \begin{tabular*}{\columnwidth}{@{\extracolsep{\fill}}lrrrl@{}}
        \toprule
        Corpus & Records & \shortstack{Nonblank\\texts}
        & \shortstack{Exact\\unique}
        & \shortstack[l]{Length (chars.)\\median [Q1, Q3]} \\
        \midrule
        \multicolumn{5}{@{}l}{\textit{Primary corpus}} \\
        \addlinespace[2pt]
        \mbox{transport-grievance~\cite{pullanikkat2024utilizing}}
        & 638 & 638 & 621 & 235 [174.25, 265] \\
        \midrule
        \multicolumn{5}{@{}l}{\textit{External corpus}} \\
        \addlinespace[2pt]
        Chinese (pooled)
        & 2,073 & 2,073 & 2,055 & 86 [51, 138] \\
        \bottomrule
    \end{tabular*}

    \par\vspace{2pt}
    \parbox{\columnwidth}{\footnotesize
    Nonblank and exact-unique counts use the exported text fields
    before normalization. Chinese uniqueness is computed across
    all three files. Lengths summarize nonblank records;
    Q1 and Q3 are quartiles.}
    \endgroup
\end{table}

The prepared transport-grievance and Chinese corpora contain 619 and 2,053 posts, with vocabularies of 1,296 and 5,002 terms, respectively; only post text enters the models. All methods receive the same prepared posts and vocabulary within each corpus and are fitted separately for each corpus and topic count.

\noindent\textit{\textbf{Evaluation metrics:}}
Each topic is described by its ten highest-weight words. \emph{NPMI} measures their pairwise association using document-level word co-occurrence, averaged within and across topics~\cite{lau2014machine,dieng2020topic}. \emph{$C_v$} measures coherence through similarity between
NPMI-based word-context vectors using 110-token windows~\cite{roder2015exploring}. All methods use the same retained, unaugmented text as the coherence reference within each corpus.

\emph{Topic diversity (TD)} is the number of distinct descriptor words divided by $10K$, measuring reduced word repetition across topics~\cite{dieng2020topic}. \emph{Stability} measures agreement between topic-word sets across the five final-model seeds. For each seed pair, topics are matched one-to-one to maximize their mean Jaccard overlap. Stability averages these matched overlaps over all ten seed pairs, accounting for arbitrary topic ordering. Higher values are preferred for all four metrics, which are interpreted jointly.

\noindent\textit{\textbf{Comparison methods.}}
We compare PEBR with eight alternatives. \emph{NMF}~\cite{lee1999learning} uses the same topic-learning backbone without borrowing. \emph{Similarity sharing} ranks PEBR's candidate union by full-post similarity and borrows from the top-ranked donors under the same weight cap and donor limit, without predictive admission. It uses the same NMF backbone. \emph{BTM}~\cite{yan2013biterm} learns topics from corpus-level word pairs. \emph{kNNTM}~\cite{lin2024combating} uses neighboring documents to augment reconstruction targets. \emph{GloCOM}~\cite{nguyen2025glocom} uses embedding-based global clustering contexts for short-text topic learning. \emph{EnCOT}~\cite{vu2025topic} uses optimal transport to align
documents and topics with global clusters. \emph{FASTopic}~\cite{wu2024fastopic} learns topics from semantic relationships among documents, topics, and words. \emph{NeuroMax}~\cite{pham2024neuromax} uses mutual information to align document representations from the topic model and a pretrained encoder, and regularizes topics into groups. 

\noindent\textit{\textbf{Experimental protocol:}}
We evaluate $K\in\{8,10,12\}$, using $K=12$ for the detailed main comparisons. Benchmark and policy tables report mean and sample SD of NPMI, $C_v$ and TD over five final-model seeds. PEBR's selected representations remain fixed across these fits. Supplementary Sections~S2--S3 provide implementation details, training budgets and language-specific adaptations. Additional topic-count results appear in Supplementary Sections~S4 and~S6; selection-robustness settings and checks are provided in Supplementary Sections~S2 and~S5. Supplementary Section~S9 reports the computing environment and recorded pipeline times.

\begin{table*}[!t]
\centering
\begingroup
\fontsize{8.5}{10}\selectfont
\setlength{\tabcolsep}{3pt}
\renewcommand{\arraystretch}{1.12}
\caption{Topic-quality comparison on the primary corpus and
the Chinese external replication.}
\label{tab:topic_model_comparison}
\resizebox{\textwidth}{!}{%
\begin{tabular}{@{}lcccc@{\hspace{8pt}}cccc@{}}
\toprule
\textbf{Model}
& \multicolumn{4}{c}{\textbf{Transport-grievance}}
& \multicolumn{4}{c}{\textbf{Chinese transport}} \\
\cmidrule(lr){2-5}\cmidrule(lr){6-9}
& NPMI $\uparrow$ & $C_v$ $\uparrow$
& TD $\uparrow$ & Stability $\uparrow$
& NPMI $\uparrow$ & $C_v$ $\uparrow$
& TD $\uparrow$ & Stability $\uparrow$ \\
\midrule

NMF
& \TIV{0.0395}{0.0218}
& \TIV{0.4978}{0.0155}
& \TIV{0.7700}{0.0225}
& $0.6240$
& \TIV{0.2279}{0.0150}
& \TIV{0.6753}{0.0120}
& \TIV{0.8167}{0.0144}
& $\mathbf{0.8366}$ \\

Similarity sharing
& \TIV{0.0361}{0.0367}
& \TIV{0.5177}{0.0266}
& \TIV{0.7967}{0.0173}
& $0.6165$
& \TIV{0.2356}{0.0154}
& \TIV{0.6825}{0.0129}
& \TIV{0.8167}{0.0102}
& $0.7518$ \\

BTM
& \TIV{0.0400}{0.0099}
& \TIV{0.4346}{0.0258}
& \TIV{0.5300}{0.0366}
& $0.4776$
& \TIV{0.0741}{0.0162}
& \TIV{0.4861}{0.0214}
& \TIV{0.4767}{0.0109}
& $0.5871$ \\

kNNTM
& \TIV{-0.3678}{0.0142}
& \TIV{0.3931}{0.0260}
& \TIV{0.9933}{0.0070}
& $0.1856$
& \TIV{-0.0610}{0.0401}
& \TIV{0.5162}{0.0317}
& \TIB{1.0000}{0.0000}
& $0.2680$ \\

GloCOM
& \TIV{-0.5583}{0.0207}
& \TIV{0.4051}{0.0250}
& \TIB{1.0000}{0.0000}
& $0.4621$
& \TIV{-0.6355}{0.0677}
& \TIV{0.4485}{0.0287}
& \TIB{1.0000}{0.0000}
& $0.2110$ \\

EnCOT
& \TIV{-0.4043}{0.0528}
& \TIV{0.4363}{0.0203}
& \TIV{0.9917}{0.0059}
& $0.1814$
& \TIV{-0.3919}{0.0817}
& \TIV{0.4503}{0.0643}
& \TIB{1.0000}{0.0000}
& $0.3249$ \\

FASTopic
& \TIV{-0.2339}{0.0533}
& \TIV{0.4223}{0.0346}
& \TIB{1.0000}{0.0000}
& $0.2489$
& \TIV{-0.3338}{0.0607}
& \TIV{0.4431}{0.0210}
& \TIB{1.0000}{0.0000}
& $0.1836$ \\

NeuroMax
& \TIV{0.0067}{0.0073}
& \TIV{0.4828}{0.0181}
& \TIV{0.8933}{0.0149}
& $0.3903$
& \TIV{0.0281}{0.0866}
& \TIV{0.5625}{0.0626}
& \TIB{1.0000}{0.0000}
& $0.2502$ \\

\midrule
\textbf{PEBR}
& \TIB{0.0564}{0.0164}
& \TIB{0.5370}{0.0180}
& \TIV{0.8100}{0.0109}
& $\mathbf{0.7012}$
& \TIB{0.2435}{0.0062}
& \TIB{0.6881}{0.0106}
& \TIV{0.7900}{0.0137}
& $0.7536$ \\

\bottomrule
\end{tabular}%
}
\endgroup
\end{table*}

\subsection{Comparative Topic Quality Across Corpora}
\label{subsec:topic_quality_comparison}

At $K=12$, PEBR has the highest mean NPMI and $C_v$
among the methods in Table~\ref{tab:topic_model_comparison}
on both corpora. Compared with NMF without borrowing and
Similarity sharing, it also has higher topic diversity
and stability on the primary corpus. On Chinese transport,
its diversity is lower than both controls, and its stability
is below NMF's but close to Similarity sharing's.
All five neural baselines have higher topic diversity
but lower mean NPMI and $C_v$ than PEBR.
We interpret coherence within each corpus because
vocabularies and word co-occurrence patterns differ.

NPMI assesses topic words using their co-occurrence in the
original posts. In a small collection of 619 short posts,
words describing the same concern may appear in separate
reports rather than together. This may partly explain the
modest NPMI scores. Borrowing changes the evidence used
to learn topics, but the original posts used to calculate
NPMI remain unchanged. PEBR's higher scores therefore
indicate improved coherence under the same evaluation
reference as the controls.

PEBR adds a predictive admission test before final topic
learning. Similarity proposes candidate donors, while
the admission test checks whether their complete mixture
improves prediction over the receiver alone and penalizes
prediction losses. This can help control which additional
context enters topic learning. However, NMF without borrowing
also has higher mean NPMI and $C_v$ than the five neural
baselines in Table~\ref{tab:topic_model_comparison}.
The benchmark differences therefore cannot be attributed
entirely to PEBR. The matched NMF and ProdLDA comparisons
in Tables~III and~IV provide more direct evidence that
predictive donor selection contributes to mean coherence
gains on the primary corpus. Supplementary Table~S14 shows the topic words associated
with an original request for an interstate bus-service
agreement.

\subsection{Controlled Comparison of Borrowing Policies}
\label{subsec:borrowing_policies}

We test whether predictive donor selection improves topic coherence when borrowing quantity and the final learner are held fixed. Table~\ref{tab:borrowing_policies} compares NMF borrowing policies on the primary corpus using the same prepared posts, vocabulary, and final NMF settings. The main block compares default PEBR (up to $\kappa$ donors) with its controls. The second compares two policies that allow at most one donor.

\begin{table}[H]
\centering
\begingroup
\fontsize{8.5}{10}\selectfont
\setlength{\tabcolsep}{2pt}
\renewcommand{\arraystretch}{1.15}
\caption{Controlled comparison of borrowing policies on the
primary corpus.}
\label{tab:borrowing_policies}

\resizebox{\columnwidth}{!}{%
\begin{tabular}{@{}lccc@{}}
\toprule
\textbf{Policy}
& NPMI $\uparrow$ & $C_v$ $\uparrow$ & TD $\uparrow$ \\
\midrule
\multicolumn{4}{@{}l@{}}{\itshape Main comparison} \\
\addlinespace[2pt]
NMF
& \TIV{0.0395}{0.0218}
& \TIV{0.4978}{0.0155}
& \TIV{0.7700}{0.0225} \\
Similarity sharing
& \TIV{0.0361}{0.0367}
& \TIV{0.5177}{0.0266}
& \TIV{0.7967}{0.0173} \\
Matched-amount sharing
& \TIV{0.0128}{0.0261}
& \TIV{0.4827}{0.0210}
& \TIV{0.7967}{0.0151} \\
Same-score prefix
& \TIV{0.0501}{0.0150}
& \TIV{0.5249}{0.0190}
& \TIV{0.7850}{0.0091} \\
\shortstack[l]{Full-pool LOO control\\(Atlas-inspired)}
& \TIV{0.0288}{0.0096}
& \TIV{0.5010}{0.0154}
& \TIV{0.7767}{0.0091} \\
\textbf{PEBR (default)}
& \TIB{0.0564}{0.0164}
& \TIB{0.5370}{0.0180}
& \TIB{0.8100}{0.0109} \\
\midrule
\multicolumn{4}{@{}l@{}}{\itshape One-donor comparison} \\
\addlinespace[2pt]
\shortstack[l]{Marginal-likelihood retrieval\\(REALM-inspired)}
& \TIV{0.0197}{0.0224}
& \TIV{0.4730}{0.0195}
& \TIV{0.8000}{0.0167} \\
\textbf{PEBR (one donor)}
& \TIB{0.0753}{0.0259}
& \TIB{0.5447}{0.0206}
& \TIB{0.8200}{0.0075} \\
\bottomrule
\end{tabular}%
}
\endgroup
\end{table}

\emph{Matched-amount sharing} selects donors by similarity and matches PEBR's realized transfer weight and number of contributing donors for each receiver at final transfer. The weights are matched in normalized count space. Posts with zero transfer under PEBR also receive zero transfer under this control.

\emph{Same-score prefix} combines reciprocal retrieval ranks
across masked views to obtain a fixed donor order. It scores each prefix of up to $\kappa$ donors using PEBR's mixture utility, including the downside penalty, under the same offered cap. It retains the best prefix if its utility exceeds the no-borrowing utility by more than $\delta$. Otherwise, it chooses no borrowing.

The \emph{Full-pool LOO control} adapts the leave-one-out idea studied in Atlas~\cite{izacard2023atlas}. Using the fixed topic predictor, it ranks donors by the drop in hidden-word predictive score when each donor is removed from the full candidate pool at the same offered weight. It combines these changes across views with a downside penalty and selects up to $\kappa$ donors without a positive-utility threshold.

\emph{Marginal-likelihood retrieval} is a REALM-inspired control~\cite{guu2020realm}. For each hidden token, it averages probabilities from the fixed predictor across candidate donors and the no-borrowing option, weighted by retrieval probabilities. The retriever is trained to maximize the regularized log marginal likelihood of the hidden tokens. At selection, it uses the visible text to choose one donor or no borrowing. One-donor PEBR uses the same choices, offered borrowing cap and final transfer rule. Supplementary Section~S4 details the fold-wise protocol.

Default PEBR yields higher mean NPMI and $C_v$ than Matched-amount sharing and Same-score prefix. The comparison with Same-score prefix uses a shared utility, suggesting that how donor groups are constructed also matters. One-donor PEBR yields higher means on all three metrics than the REALM-inspired control, and the two policies differ in transfer coverage. In this run, one-donor PEBR also yields higher mean NPMI and $C_v$ than default PEBR. Supplementary Table~S6 reports the Chinese-corpus policy results.

\noindent\emph{PEBR with ProdLDA.}
We use the neural topic model ProdLDA~\cite{srivastava2017autoencoding} as the final learner and reuse the PEBR and Matched-amount sharing actions from the main masking run. PEBR's actions were selected using the same fixed, fold-excluded NMF predictor. ProdLDA encodes the original word counts in all three conditions. Under no borrowing, the reconstruction target is the original word counts. Under either borrowing policy, the target is a normalized mixture of post and donor word frequencies scaled to the post's original token count. The two borrowing policies match each post's realized transfer weight and contributing donor count. All conditions use the same architecture and training settings, with five paired training seeds per corpus.

Together, the matched comparisons in Tables~\ref{tab:borrowing_policies} and~\ref{tab:prodlda} show that predictive donor selection can improve mean coherence within NMF and ProdLDA on the primary corpus. Each comparison fixes the learner's architecture and training settings and matches which posts borrow, their realized transfer weights and contributing donor counts.

\begin{table}[!t]
\centering
\caption{ProdLDA coherence differences on the primary corpus. Parentheses count seeds with positive differences.}
\label{tab:prodlda}
\begingroup
\footnotesize
\setlength{\tabcolsep}{3pt}
\renewcommand{\arraystretch}{1.12}
\begin{tabular}{@{}lcc@{}}
\toprule
Comparison & $\Delta\mathrm{NPMI}$ & $\Delta C_v$ \\
\midrule
\shortstack[l]{PEBR minus\\No borrowing}
  & $+0.0979\pm0.0659$ (5/5)
  & $+0.0362\pm0.0255$ (5/5) \\
\addlinespace[2pt]
\shortstack[l]{PEBR minus\\Matched-amount\\sharing}
  & $+0.0389\pm0.0456$ (5/5)
  & $+0.0349\pm0.0506$ (3/5) \\
\bottomrule
\end{tabular}
\endgroup
\end{table}

On the Chinese corpus, ProdLDA with PEBR improves both mean coherence measures over no borrowing. Matched-amount sharing yields higher means than PEBR on both measures. Supplementary Section~S4.1 reports the fitting details and Chinese results.

\subsection{Robustness of Evidence Selection}
\label{subsec:selection_robustness}

We test whether PEBR's coherence gains persist when different words are hidden during evidence selection. On the primary corpus, we repeat retrieval and selection using four prespecified sets of masked views, holding the data, family folds, predictive references and rule settings fixed. In each repeat, we rebuild the matched-amount control to match PEBR's realized transfer weight and number of contributing donors for each receiver.

Table~\ref{tab:selection_robustness} reports mean $\pm$ sample SD across four selection-repeat effects, each averaging five paired final-model differences. Effects are PEBR minus comparator, and Positive counts repeats favoring PEBR. Both coherence measures favor PEBR in all four repeats against NMF, Similarity sharing, Matched-amount sharing and the Full-pool LOO control. Against Same-score prefix, $C_v$ favors PEBR in all four repeats and NPMI in three. The matched-amount result supports a donor-selection benefit across the tested masks while borrowing quantity remains controlled.

We kept the masked views fixed and ran two separate checks on the primary corpus. We changed the predictors' starting values in one check and reassigned post families to folds in the other. In every setting tested, PEBR had higher mean NPMI and $C_v$ than Matched-amount sharing and Same-score prefix. Supplementary Sections~S2 and~S5 give the settings and full results.

\begin{table}[!t]
\centering
\begingroup
\fontsize{8.5}{10}\selectfont
\setlength{\tabcolsep}{1.5pt}
\renewcommand{\arraystretch}{1.15}
\caption{Paired coherence effects on the primary corpus.}
\label{tab:selection_robustness}

\resizebox{\columnwidth}{!}{%
\begin{tabular}{@{}lcccc@{}}
\toprule
\textbf{Comparator}
& \multicolumn{2}{c}{$\Delta$NPMI}
& \multicolumn{2}{c}{$\Delta C_v$} \\
\cmidrule(lr){2-3}\cmidrule(lr){4-5}
& Mean $\pm$ SD & Positive
& Mean $\pm$ SD & Positive \\
\midrule

NMF
& \TIV{+0.0184}{0.0114} & 4/4
& \TIV{+0.0409}{0.0105} & 4/4 \\

\begin{tabular}[c]{@{}l@{}}Similarity\\sharing\end{tabular}
& \TIV{+0.0218}{0.0114} & 4/4
& \TIV{+0.0211}{0.0105} & 4/4 \\

\begin{tabular}[c]{@{}l@{}}Matched-amount\\sharing\end{tabular}
& \TIV{+0.0343}{0.0179} & 4/4
& \TIV{+0.0458}{0.0171} & 4/4 \\

\begin{tabular}[c]{@{}l@{}}Same-score\\prefix\end{tabular}
& \TIV{+0.0153}{0.0145} & 3/4
& \TIV{+0.0230}{0.0171} & 4/4 \\

\begin{tabular}[c]{@{}l@{}}Full-pool\\LOO control\end{tabular}
& \TIV{+0.0341}{0.0083} & 4/4
& \TIV{+0.0453}{0.0092} & 4/4 \\

\bottomrule
\end{tabular}%
}
\endgroup
\end{table}

\subsection{Component Analysis and Parameter Sensitivity}
\label{subsec:components_sensitivity}

We examine which parts of PEBR affect topic quality and how the results respond to the borrowing cap and downside weight. Table~\ref{tab:ablation} compares the complete rule with four variants. \emph{Without visible-word loss term} removes only the cost for worsening visible-word prediction. \emph{Without downside penalty} sets $\lambda=0$. \emph{Individual-donor scoring} replaces each complete-mixture
view score with the average of its single-donor scores. \emph{Single-view selection} uses one masked view and its candidate list, changing both retrieval coverage and the number of scoring views. The corpus, family folds, predictive references and final NMF settings are shared across variants. Five final-fit scores are averaged within each selection repeat; the table reports means and sample SDs across four repeats.

\begin{table}[H]
\centering
\begingroup
\fontsize{8.5}{10}\selectfont
\setlength{\tabcolsep}{2pt}
\renewcommand{\arraystretch}{1.15}
\caption{Component analysis across four selection repeats on the
primary corpus}
\label{tab:ablation}

\resizebox{\columnwidth}{!}{%
\begin{tabular}{@{}lccc@{}}
\toprule
\textbf{Variant}
& NPMI $\uparrow$ & $C_v$ $\uparrow$ & TD $\uparrow$ \\
\midrule

\textbf{PEBR}
& \TIB{0.0579}{0.0114}
& \TIV{0.5387}{0.0105}
& \TIV{0.8021}{0.0185} \\

\begin{tabular}[c]{@{}l@{}}Without visible-\\word loss term\end{tabular}
& \TIV{0.0496}{0.0148}
& \TIV{0.5326}{0.0066}
& \TIV{0.7996}{0.0096} \\

\begin{tabular}[c]{@{}l@{}}Without downside\\penalty\end{tabular}
& \TIV{0.0578}{0.0165}
& \TIV{0.5371}{0.0100}
& \TIV{0.8075}{0.0109} \\

\begin{tabular}[c]{@{}l@{}}Individual-donor\\scoring\end{tabular}
& \TIV{0.0529}{0.0170}
& \TIB{0.5402}{0.0115}
& \TIB{0.8258}{0.0042} \\

\begin{tabular}[c]{@{}l@{}}Single-view\\selection\end{tabular}
& \TIV{0.0421}{0.0225}
& \TIV{0.5139}{0.0273}
& \TIV{0.8029}{0.0096} \\

\bottomrule
\end{tabular}%
}
\endgroup
\end{table}

Removing the visible-word loss term lowers both mean coherence scores in Table~\ref{tab:ablation}. This supports penalizing borrowing that worsens prediction of the words already visible in the post. Single-view selection also lowers both means. This variant changes both the candidate donors available and the number of views scored. PEBR has the highest mean NPMI, and individual-donor scoring has the highest mean $C_v$ and TD.

Removing the downside penalty changes mean coherence only slightly in this ablation. At the main topic count, retaining the penalty reduces both the fraction of posts with a protected-word prediction loss and the mean loss in all four audit holdouts (Supplementary Section~S7 and Table~S12). Additional component results appear in Supplementary Section~S6.

Table~\ref{tab:sensitivity} varies one parameter at a time using the main masking seed and five final fits. The defaults $\beta_{\max}=1/3$ and $\lambda=1$ were fixed before the sweep and used in the benchmark comparisons. Among the tested borrowing caps, $\beta_{\max}=1/3$ gives the highest mean coherence scores and stability. Among the tested downside weights, $\lambda=2$ gives the highest mean coherence scores, and $\lambda=1$ gives the highest stability across final fits.

\begin{table}[!t]
\centering
\begingroup
\fontsize{8.5}{10}\selectfont
\setlength{\tabcolsep}{1.5pt}
\renewcommand{\arraystretch}{1.15}
\caption{Parameter sensitivity on the primary corpus.}
\label{tab:sensitivity}

\resizebox{\columnwidth}{!}{%
\begin{tabular}{@{}lcccc@{}}
\toprule
Parameter & Value
& NPMI $\uparrow$ & $C_v$ $\uparrow$ & Stability $\uparrow$ \\
\midrule

$\beta_{\max}$ & $1/6$
& \TIV{0.0426}{0.0125}
& \TIV{0.5219}{0.0150}
& $0.6732$ \\

$\beta_{\max}$ & $1/3$
& \TIB{0.0564}{0.0164}
& \TIB{0.5370}{0.0180}
& $\mathbf{0.7012}$ \\

$\beta_{\max}$ & $1/2$
& \TIV{0.0544}{0.0170}
& \TIV{0.5119}{0.0101}
& $0.6722$ \\

\midrule

$\lambda$ & $0$
& \TIV{0.0598}{0.0166}
& \TIV{0.5383}{0.0171}
& $0.6358$ \\

$\lambda$ & $0.5$
& \TIV{0.0411}{0.0118}
& \TIV{0.5198}{0.0122}
& $0.6673$ \\

$\lambda$ & $1$
& \TIV{0.0564}{0.0164}
& \TIV{0.5370}{0.0180}
& $\mathbf{0.7012}$ \\

$\lambda$ & $2$
& \TIB{0.0654}{0.0136}
& \TIB{0.5418}{0.0148}
& $0.6554$ \\

\bottomrule
\end{tabular}%
}
\endgroup
\end{table}

\subsection{Effect of Corpus Size}
\label{subsec:corpus_size}

\begin{figure}[H]
    \centering
    \includegraphics[width=\columnwidth]{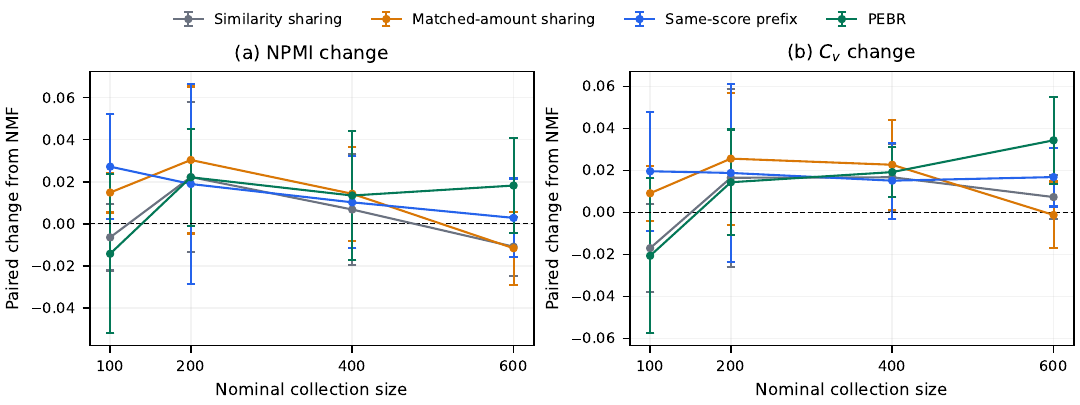}
    \caption{Effect of corpus size on paired coherence changes
    from NMF on the primary corpus.}
    \label{fig:corpus_size}
\end{figure}

Reducing the collection size limits both the evidence for learning topics and the pool of potential donors. Figure~\ref{fig:corpus_size} examines this setting on the primary corpus using five fixed, family-aware sampling ladders, each with nested collections of 100, 200, 400 and 600 posts. At each size, methods share the sampled posts and five final-model seeds. Vocabulary filtering, predictive-reference fitting, retrieval and evidence selection are repeated within each sample, with borrowing defaults fixed.

Panels~(a) and~(b) show paired NPMI and $C_v$ changes from NMF fitted on the same sample with the same seed. Positive and negative values indicate gains and losses, respectively. Changes are averaged over seeds within each ladder and then across the five ladders. Error bars show the sample SD across ladder means. They describe variability across overlapping samples and are not confidence intervals. Both metrics use the full, unaugmented primary corpus as the coherence reference.

Relative to NMF without borrowing, PEBR has lower mean NPMI and $C_v$ at 100 posts and higher means at 200, 400, and 600 posts. Matched-amount sharing gives higher mean changes on both measures at the three smaller sizes. At 600 posts, PEBR gives the largest mean gains among the displayed policies on both measures. Its $C_v$ gain is positive in all five sampling ladders at 400 and 600 posts.

The 600-post samples are distinct from the full-corpus comparison in Section~IV-C. Supplementary Section~S8.1 reports sample vocabulary sizes, and the numerical archive lists the sampled source rows.

\subsection{Grouping Related Transport Complaints}
\label{subsec:transport_interpretation}

We examined which complaints appear together when an analyst reads only a few posts per topic. We compared three NMF conditions using the same unlabelled posts: no borrowing, Matched-amount sharing, and PEBR. All conditions used the same final NMF settings, and Matched-amount sharing matched PEBR's realized borrowing weight and number of contributing donors for each post.

After fitting, we selected parking and rail-coach air conditioning as exploratory examples from the learned outputs. For each topic, we ranked original posts by its normalized contribution to each post, keeping the highest-ranked report from each near-duplicate group. We checked all twelve topics at two reading limits: five and ten posts per topic. At each limit, a fit qualified for a concern if any one topic contained at least two supporting reports.

Panel~A of Table~\ref{tab:transport_decisions} reports the number of qualifying fits at each reading limit. Panel~B shows the original post IDs and ranks for two illustrative comparisons selected after inspecting the results. Supplementary Section~S8.4 and the accompanying archive provide concern definitions, detailed results, rankings, donor records, and case-selection details.

\begin{table}[H]
\centering
\caption{Related complaints presented within a limited topic
review.}
\label{tab:transport_decisions}
\begingroup
\scriptsize
\setlength{\tabcolsep}{1.5pt}
\renewcommand{\arraystretch}{1.03}

\begin{tabularx}{\columnwidth}
{@{}>{\raggedright\arraybackslash}X
>{\centering\arraybackslash}p{0.12\columnwidth}
>{\centering\arraybackslash}p{0.16\columnwidth}
>{\centering\arraybackslash}p{0.19\columnwidth}
>{\centering\arraybackslash}p{0.14\columnwidth}@{}}
\toprule
\multicolumn{5}{@{}p{\columnwidth}@{}}{
\textbf{A. Fits with at least two supporting reports in one topic}} \\
\midrule
\textbf{Concern assessed after fitting}
& \shortstack{\textbf{Posts}\\\textbf{reviewed}\\\textbf{per topic}}
& \shortstack{\textbf{NMF}\\\textbf{without}\\\textbf{borrowing}}
& \shortstack{\textbf{Matched-}\\\textbf{amount}\\\textbf{sharing}}
& \shortstack{\textbf{NMF with}\\\textbf{PEBR}} \\
\midrule

Prohibited or obstructive on-street parking
& 5  & 0/5 & 0/20 & \textbf{9/20} \\
& 10 & 1/5 & 10/20 & \textbf{16/20} \\

\addlinespace[1pt]
Rail-coach air conditioning
& 5  & 2/5 & 8/20 & \textbf{15/20} \\
& 10 & 5/5 & 19/20 & \textbf{20/20} \\

\bottomrule
\end{tabularx}

\vspace{3pt}

\begin{tabularx}{\columnwidth}
{@{}>{\raggedright\arraybackslash}p{0.18\columnwidth}
>{\raggedright\arraybackslash}p{0.19\columnwidth}
>{\raggedright\arraybackslash}p{0.22\columnwidth}
>{\raggedright\arraybackslash}X@{}}
\toprule
\multicolumn{4}{@{}p{\columnwidth}@{}}{
\textbf{B. Supporting reports within the displayed topics'
first five posts}} \\
\midrule
\textbf{Finding}
& \textbf{NMF without borrowing}
& \textbf{Matched-amount sharing}
& \textbf{NMF with PEBR} \\
\midrule

Parking complaints across locations
& \textbf{0 reports.}
& \textbf{1 report.}
  Parked vehicles blocked buses
  (ID~596, rank~1).
& \textbf{2 reports.}
  The bus-obstruction report
  (ID~596, rank~1) and an illegal-parking complaint
  from another location (ID~629, rank~4). \\

\addlinespace[1pt]
Rail-coach air-conditioning complaints
& \textbf{1 report.}
  A broken AC door hinge and ineffective cooling
  (ID~434, rank~5).
& \textbf{2 reports.}
  AC out of service
  (ID~437, rank~4; ID~363, rank~5).
& \textbf{3 reports.}
  The same two reports
  (ID~363, rank~2; ID~437, rank~4), plus a report
  of a tripping power supply and no AC
  (ID~561, rank~5). \\

\bottomrule
\end{tabularx}
\endgroup
\end{table}

\noindent\textbf{Parking complaints brought together.}

Post~596 reports that ``Buses can't pass due to parking on both sides'' at the Kidwai Nagar junction. Matched-amount sharing borrowed from posts about a bus that overshot a stop, a damaged bus, and a delayed service. PEBR selected a donor group that included post~629, an illegal-parking complaint from Ghatkopar West. This donor supplied word evidence including \emph{illegal} and \emph{parking} to post~596's training representation.

After topic fitting, we examined the topic with the largest contribution to post~596 under each method. Without borrowing, posts~596 and~629 ranked 19th and 30th in the displayed topic. Matched-amount sharing ranked them first and 21st, while PEBR ranked them first and fourth. In this comparison, only PEBR placed both complaints within the first five posts of its displayed topic. An analyst reading those five posts would therefore see related parking complaints from two locations to investigate. Across fits, at least two parking reports appeared together within five posts of one topic in nine of twenty PEBR fits and in none of the control fits. At ten posts per topic, both controls also grouped parking reports in some fits (Panel~A).

\noindent\textbf{A more complete view of coach AC complaints.}

Air-conditioning complaints were already visible under all three methods in the illustrated comparison. Among the first five posts of its displayed topic, NMF without borrowing showed one report about a broken AC door hinge and ineffective cooling (post~434). Matched-amount sharing showed two reports: ``coach no b2 ac is not working'' (post~437) and ``No AC and No Water'' (post~363). PEBR showed those same two reports and an additional complaint, post~561. This post states ``No AC in coach'' and describes a tripping power supply in coach~B3 of train~12137. 

Post~561 ranked fifth in the PEBR topic and ninth in the Matched-amount sharing topic. An analyst reading the first five posts would therefore encounter this additional complaint with PEBR and could use its train and coach details to check the reported problem against maintenance records. At ten posts per topic, all three methods grouped at least two AC reports in all or nearly all fits (Panel~A). This example shows a more complete set of related complaints within the shorter review list.

\section{Conclusion}
\label{sec:conclusion}

PEBR can improve topic coherence without increasing the final learner's capacity. On the primary corpus it gives higher mean NPMI and $C_v$ than Matched-amount sharing with both NMF and ProdLDA. These comparisons match each post's realized borrowing weight and number of contributing donors. Each learner's architecture and training settings are held fixed. With NMF, both coherence measures favour PEBR over this control in all four selection repeats. Exploratory transport cases also show more frequent grouping of related parking and coach air-conditioning complaints within five-post topic reviews. Under the fixed predictor, admitted groups increase the mean log probability of the post's retained words across selection views, compared with no borrowing. The realized donor weight bounds the total variation distance between the original and supplemented normalized word-frequency distributions before TF--IDF weighting. The downside penalty can reduce average protected-word losses at $K=12$, even when coherence changes little. Benefits vary with corpus, topic count and collection size. PEBR has lower mean coherence than NMF without borrowing at 100 posts. With ProdLDA on Chinese transport, Matched-amount sharing has higher mean coherence than PEBR.

\appendices

\bibliographystyle{IEEEtran}        

\bibliography{ref_2}

\end{document}


\maketitle\vspace{-1.5cm}

\section{Proofs of the propositions}
\label{sec:S_proofs}

This section provides the proofs of Propositions~1 and~2
in the main text. The notation is unchanged, and the
identities needed for each proof are recalled below.

\subsection{Proof of Proposition 1: Predictive surplus on the selection views}
\label{subsec:S_predictive_surplus_proof}

All actions are evaluated on the same $M\geq1$ valid
selection views using the same fixed predictor, which
assigns strictly positive word probabilities.
Assume $\delta>0$ and $\lambda\geq0$.
Let $a_i=(S_i,\beta_i)$ be a returned action with
$S_i\ne\varnothing$, and let $a_0=(\varnothing,0)$
denote no borrowing.

Let $\Delta_{H,i}^{(m)}(a)$ and $\Delta_{V,i}^{(m)}(a)$
denote the changes in mean hidden- and visible-word
log probability relative to no borrowing.
The hidden-token share is
$\nu_i^{(m)}=t_i^{(m)}/n_i\in(0,1)$.
For $[z]_+=\max\{z,0\}$, the view score is
\[
G_i^{(m)}(a)
=\nu_i^{(m)}\Delta_{H,i}^{(m)}(a)
 -(1-\nu_i^{(m)})[-\Delta_{V,i}^{(m)}(a)]_+.
\]
Because the hidden and visible counts partition the
receiver's retained counts, the mean log-probability
gain over all retained tokens in view $m$ is
\[
\Gamma_i^{(m)}(a)
=\nu_i^{(m)}\Delta_{H,i}^{(m)}(a)
 +(1-\nu_i^{(m)})\Delta_{V,i}^{(m)}(a).
\]
The averages and utility satisfy
\[
\begin{aligned}
\overline{\Gamma}_i(a)
 &=\frac1M\sum_{m=1}^{M}\Gamma_i^{(m)}(a),
 &\overline{G}_i(a)
 &=\frac1M\sum_{m=1}^{M}G_i^{(m)}(a),\\
D_i(a)
 &=\frac1M\sum_{m=1}^{M}[-G_i^{(m)}(a)]_+,
 &J_i(a)
 &=\overline{G}_i(a)-\lambda D_i(a).
\end{aligned}
\]

\paragraph{Proof.}
Let $a^{(0)}=a_0,\ldots,a^{(s)}=a_i$ be the sequence
of accepted actions.
Each accepted extension adds one donor, so
$s=|S_i|\geq1$.
No borrowing gives $J_i(a_0)=0$.
The admission rule requires
$J_i(a^{(\ell)})>J_i(a^{(\ell-1)})+\delta$
for every $\ell=1,\ldots,s$.
Summing these improvements gives
\[
\begin{aligned}
J_i(a_i)
 &=\sum_{\ell=1}^{s}
   \bigl[J_i(a^{(\ell)})-J_i(a^{(\ell-1)})\bigr]\\
 &>s\delta.
\end{aligned}
\]
Consequently,
\[
\overline{G}_i(a_i)
=J_i(a_i)+\lambda D_i(a_i)
>\lambda D_i(a_i)+s\delta.
\]
For each view, the identity $z+[-z]_+=[z]_+$ gives
\[
\begin{aligned}
\Gamma_i^{(m)}(a_i)-G_i^{(m)}(a_i)
 &=(1-\nu_i^{(m)})
   \bigl(\Delta_{V,i}^{(m)}(a_i)
         +[-\Delta_{V,i}^{(m)}(a_i)]_+\bigr)\\
 &=(1-\nu_i^{(m)})
   [\Delta_{V,i}^{(m)}(a_i)]_+
 \geq0.
\end{aligned}
\]
Averaging over the same $M$ views therefore gives
$\overline{\Gamma}_i(a_i)\geq\overline{G}_i(a_i)$.
Since $D_i(a_i)\geq0$, $\lambda\geq0$,
$s=|S_i|\geq1$ and $\delta>0$, we obtain
\[
\overline{\Gamma}_i(a_i)
\geq\overline{G}_i(a_i)
>\lambda D_i(a_i)+|S_i|\delta
\geq\delta>0.
\]
This proves Proposition~1. \hfill$\square$

\subsection{Proof of Proposition 2: Bounded change in normalized counts}
\label{subsec:S_borrowing_bound_proof}

Let $n_i>0$, so the receiver's normalized word-count
vector $\mathbf p_i$ is a probability vector.
For the returned action $a_i=(S_i,\beta_i)$,
let $S_i$ be the selected donor set.
Here $\beta_i=\beta_{\max}$ when $S_i\ne\varnothing$
and $\beta_i=0$ otherwise, with $0<\beta_{\max}<1$.

Let $\mathcal C_i^{\mathrm{full}}$ be the eligible donor
list retrieved using the full receiver text.
Write $A_i=S_i\cap\mathcal C_i^{\mathrm{full}}$ for the
contributing donor set and $\alpha_i$ for its realized
combined weight. Let $\mathbf r_i$ be the vector
produced by final transfer. Each $\mathbf p_j$, $j\in A_i$,
is a probability vector by donor eligibility.
For probability vectors $\mathbf u$ and $\mathbf v$,
\[
\operatorname{TV}(\mathbf u,\mathbf v)
=\tfrac12\|\mathbf u-\mathbf v\|_1.
\]

\paragraph{Proof.}
If $A_i=\varnothing$, the mixing rule gives
$\alpha_i=0$ and $\mathbf r_i=\mathbf p_i$.
Thus $\mathbf r_i$ is a probability vector and
\[
\operatorname{TV}(\mathbf r_i,\mathbf p_i)
=0=\alpha_i\leq\beta_i\leq\beta_{\max}.
\]

If $A_i\ne\varnothing$, then $S_i\ne\varnothing$
and $\beta_i=\beta_{\max}$.
Since $A_i\subseteq S_i$, the mixing rule gives
\[
0<\alpha_i
=\beta_i\frac{|A_i|}{|S_i|}
\leq\beta_i\leq\beta_{\max}<1.
\]
Define the average contributing-donor distribution by
\[
\overline{\mathbf p}_i
=\frac1{|A_i|}\sum_{j\in A_i}\mathbf p_j.
\]
It is a probability vector because each contributing
donor distribution is nonnegative and sums to one.
The mixture can therefore be written as
\[
\mathbf r_i=(1-\alpha_i)\mathbf p_i
           +\alpha_i\overline{\mathbf p}_i.
\]
Both coefficients are nonnegative, so
$\mathbf r_i\geq\mathbf0$, and
\[
\sum_{v=1}^{V}r_{iv}
=(1-\alpha_i)\sum_{v=1}^{V}p_{iv}
 +\alpha_i\sum_{v=1}^{V}\overline p_{iv}
=1.
\]
Moreover,
\[
\begin{aligned}
\operatorname{TV}(\mathbf r_i,\mathbf p_i)
 &=\frac{\alpha_i}{2}
   \|\overline{\mathbf p}_i-\mathbf p_i\|_1\\
 &\leq\frac{\alpha_i}{2}
   \bigl(\|\overline{\mathbf p}_i\|_1
         +\|\mathbf p_i\|_1\bigr)\\
 &=\alpha_i.
\end{aligned}
\]
Combining both cases proves
\[
\mathbf r_i\geq\mathbf0,\qquad
\sum_{v=1}^{V}r_{iv}=1,\qquad
\operatorname{TV}(\mathbf r_i,\mathbf p_i)
\leq\alpha_i\leq\beta_i\leq\beta_{\max},
\]
as stated in Proposition~2. \hfill$\square$

\section{Essential preparation and model settings}
\label{sec:S1}

The main text defines candidate construction and the borrowing rule.
Table~\ref{tab:S_settings} summarizes the protocol; preparation
and numerical details follow below.

\begingroup
\fontsize{8.8}{10.4}\selectfont
\setlength{\tabcolsep}{4pt}
\renewcommand{\arraystretch}{1.08}
\begin{longtable}{@{}p{0.22\linewidth}p{0.73\linewidth}@{}}
\caption{Principal settings of the revised study.}
\label{tab:S_settings}\\
\toprule
Item & Setting \\
\midrule
\endfirsthead

\multicolumn{2}{l}{\small Table \thetable\ continued}\\
\toprule
Item & Setting \\
\midrule
\endhead

\midrule
\multicolumn{2}{r}{\scriptsize Continued on next page}\\
\endfoot
\bottomrule
\endlastfoot

Core grid &
$K\in\{8,10,12\}$; references and final models use the same $K$.
Detailed main comparisons use $K=12$. \\

PEBR defaults &
$Q=5$, $M=20$, $L=20$, $\kappa=3$,
$\beta_{\max}=1/3$, $\lambda=1$, $\delta=10^{-8}$
and $\epsilon=\eta=0.1$. \\

Positive offer &
Every nonempty action offers $\beta_{\max}$, divided equally
among selected donors. Unavailable shares remain with
the receiver. \\

Model fitting &
Final seeds 0--4; default predictive-reference seed 0.
Selected inputs stay fixed across final fits.
The main comparison uses masking seed 3711. \\

Selection repeats &
Masking seeds 3711, 4711, 5711 and 6711, with five final
fits per bank. Development masking seed 2711 is excluded
from fresh-repeat summaries. \\

Reference/fold checks &
Reference seeds 1 and 2 with fold seed 2710;
fold seeds 3710 and 4710 with reference seed 0.
Masking seed stays 3711; changed folds rebuild references
and donor eligibility. \\

Protected words &
Fresh outer seeds 3712, 4712, 5712 and 6712;
inner masking seed 2711. Reserve 20\% of retained types,
rounded up. Earlier outer seed 2712 is excluded
from fresh summaries. \\

Parameters &
Vary $\beta_{\max}\in\{1/6,1/3,1/2\}$ or
$\lambda\in\{0,0.5,1,2\}$ one at a time, at $K=12$,
mask 3711 and final seeds 0--4.
Benchmark defaults remain fixed. \\

\end{longtable}
\endgroup

English texts are HTML-decoded and lowercased.
Remove URLs, user placeholders, digit-bearing tokens and
scikit-learn stopwords, retaining \emph{no}, \emph{not},
\emph{nor} and \emph{never}.
Keep alphabetic tokens of at least two characters;
no stemming or lemmatization is used.
Chinese files are pooled, NFKC-normalized and HTML-decoded;
remove URLs, mentions and fixed platform markers, then
segment with Jieba 0.42.1 (HMM), using the fixed stopword
list with ten negation exemptions.
Both corpora use minimum document frequency two.

Text families are connected components of character-boundary
TF--IDF cosine similarity $\geq0.9$ over $3$--$5$-grams;
whole families are shuffled with seed 2710 and assigned
cyclically to folds.
Frozen encoders are English \code{all-MiniLM-L6-v2}
(maximum length 256) and Chinese
\code{paraphrase-multilingual-MiniLM-L12-v2}
(maximum length 128), with attention-mask mean pooling
and unit-normalized vectors.
NMF uses random initialization, coordinate descent,
squared Frobenius loss, tolerance $10^{-4}$ and at most
2,000 iterations.
Nonnegative least squares uses float64, normalized KKT
tolerance $5\times10^{-9}$ and BVLS fallback tolerance
$10^{-12}$, without regularization.

For receiver fold $f$, let
$\mathcal A=\{j:f(j)\ne f\}$.
The IDF weights and smoothed unigram prior are
\begin{equation}
\omega^{\mathcal A}_{v}
=1+\log\frac{1+|\mathcal A|}
{1+\operatorname{df}_{\mathcal A}(v)},
\qquad
g_{fv}=
\frac{\eta+\sum_{j\in\mathcal A}x_{jv}}
{\eta V+\sum_{j\in\mathcal A}n_j}.
\label{eq:S_idf_prior}
\end{equation}
Here
$\operatorname{df}_{\mathcal A}(v)
=|\{j\in\mathcal A:x_{jv}>0\}|$,
$\boldsymbol\omega_f=(\omega_v^{\mathcal A})_{v=1}^{V}$
and $\mathbf g_f=(g_{fv})_{v=1}^{V}$.
All logarithms are natural.

For a positive IDF vector $\boldsymbol\omega$, define
\begin{equation}
\mathcal T_{\boldsymbol\omega}(\mathbf u)
=\frac{\mathbf u\odot\boldsymbol\omega}
       {\|\mathbf u\odot\boldsymbol\omega\|_2}
\quad(\mathbf u\ne\mathbf0),
\qquad
\mathcal T_{\boldsymbol\omega}(\mathbf0)=\mathbf0.
\label{eq:S_weighted_rows}
\end{equation}
For fold $f$, fit the reference dictionary
$\mathbf H^{(-f)}$ to rows
$\mathcal T_{\boldsymbol\omega_f}(\mathbf x_j)$,
$j\in\mathcal A$, using the NMF settings above.
For a nonnegative input row $\mathbf u$, define
\begin{equation}
\begin{aligned}
\mathbf z_f(\mathbf u)
&\in\underset{\mathbf z\in\mathbb R_{\geq0}^{K}}
  {\operatorname{argmin}}\,
  \|\mathbf u\odot\boldsymbol\omega_f
     -\mathbf z\mathbf H^{(-f)}\|_2^2,\\
\mathbf y_f(\mathbf u)
&=(\mathbf z_f(\mathbf u)\mathbf H^{(-f)})
  \oslash\boldsymbol\omega_f,\\
\mathcal P_f(\mathbf u)
&=(1-\epsilon)
  \frac{\mathbf y_f(\mathbf u)}
       {\|\mathbf y_f(\mathbf u)\|_1}
  +\epsilon\mathbf g_f.
\end{aligned}
\label{eq:S_predictor}
\end{equation}
Here $\odot$ and $\oslash$ denote elementwise multiplication
and division.
If reconstructed mass is zero, set
$\mathcal P_f(\mathbf u)=\mathbf g_f$.
The dictionary, IDF weights and prior remain fixed during
selection.
Query $\ell_2$ normalization is omitted because the
unregularized nonnegative least-squares reconstruction is
positively homogeneous; word-mass normalization removes
this scale.

For final topic learning, estimate $\boldsymbol\omega$ using
the IDF formula in \eqref{eq:S_idf_prior} over all original
posts.
Let $\mathbf T$ and $\widetilde{\mathbf T}$ contain rows
$\mathcal T_{\boldsymbol\omega}(\mathbf p_i)$ and
$\mathcal T_{\boldsymbol\omega}(\mathbf r_i)$, respectively.
Using $\mathbf x_i$ instead of $\mathbf p_i$ gives identical
original rows after normalization.
Final dictionary fitting, original-post inference and
topic contributions use
\begin{equation}
\begin{aligned}
\underset{\mathbf U\geq0,\,\mathbf H\geq0}
{\operatorname{minimize}}\quad&
\tfrac12\|\widetilde{\mathbf T}-\mathbf U\mathbf H\|_F^2,\\
\mathbf w_i
&\in\underset{\mathbf w\geq0}{\operatorname{argmin}}\,
  \|\mathbf T_{i:}-\mathbf w\mathbf H\|_2^2,\\
\theta_{ik}
&=\frac{W_{ik}\|\mathbf H_{k:}\|_1}
{\sum_{\ell=1}^{K}W_{i\ell}\|\mathbf H_{\ell:}\|_1}.
\end{aligned}
\label{eq:S_final_model}
\end{equation}
Here $\mathbf U$ contains coefficients for supplemented
inputs, while the rows $\mathbf w_i$ form the reported
original-post matrix $\mathbf W$.
The final dictionary is learned afresh and held fixed
during original-post inference.
The Frobenius norm is denoted by $\|\cdot\|_F$.
The quantity $\|\mathbf H_{k:}\|_1$ is the total word
weight of topic $k$.
If the contribution denominator is zero, set all
contributions for that post to zero.

\section{Baseline settings and training-budget check}\label{sec:S_baselines}

We use the GloCOM authors' released implementation and their
kNNTM reproduction. We adapt the released EnCOT, FASTopic and
NeuroMax implementations to the prepared corpora.
Table~\ref{tab:S_baseline_settings} and the following text
specify the model settings, training budgets and input
adaptations for both languages.
Source and model revisions are retained in the accompanying
numerical records.

\begingroup\fontsize{8.8}{10.4}\selectfont\setlength{\tabcolsep}{4pt}\renewcommand{\arraystretch}{1.08}
\begin{longtable}{@{}p{0.22\linewidth}p{0.73\linewidth}@{}}
\caption{Baseline configurations.}\label{tab:S_baseline_settings}\\
\toprule
Item & Setting \\
\midrule\endfirsthead
\multicolumn{2}{l}{\small Table \thetable\ continued}\\
\toprule
Item & Setting \\
\midrule\endhead
\midrule\multicolumn{2}{r}{\scriptsize Continued on next page}\\\endfoot
\bottomrule\endlastfoot
BTM & \code{bitermplus} 1.0.0; 1,000 Gibbs iterations; document prior $50/K$, word prior 0.01 and window 15. Chinese inputs use ordered retained Jieba segments. \\
{\raggedright kNNTM and GloCOM training\par} & Adam; learning rate 0.002, batch size 200 and 200 hidden units. Main comparisons use 400 epochs; the budget check also evaluates 200 epochs. \\
kNNTM & 30 neighbors, 20 warm-up epochs; native \code{alpha}=1, \code{eta}=0.2 and \code{rho}=0.6. \\
GloCOM & 40 contexts, augmentation weight 0.5, ECR weight 60, temperature 0.2, prior variance 0.1 and zero dropout. Clustering uses seed 0 and ten initializations. \\
Vocabulary embeddings & English GloVe 6B: 300 dimensions for kNNTM and 200 for GloCOM; 1,273/1,296 terms covered. The 23 missing vectors use fixed hash-based $\mathcal N(0,0.6^2)$ initialization. Chinese uses frozen multilingual embeddings with centered, unwhitened full-SVD PCA to the same dimensions. \\
EnCOT (\href{https://github.com/manhdo249/EnCOT/commit/8ac3592165cc7851676be2776b314eb6e44e9388}{\texttt{8ac3592}}) &
200 epochs, batch size 200, 200 hidden units, no dropout. Concatenate post counts with pooled counts from its K-means context (30 contexts, seed 0, 10 initializations). Use 30 learned clusters, ECR weight 30, and unit weights for both transport alignment losses. \\
FASTopic (\href{https://github.com/BobXWu/FASTopic/commit/51150f1ac22c4599ab0e390b14c031a98cffed68}{\texttt{51150f1}}) &
200 full-batch epochs. Set \code{DT_alpha} to 3, \code{TW_alpha} to 2, and \code{theta_temp} to 1. \\
NeuroMax (\href{https://github.com/Fsoft-AIC/NeuroMax/commit/98a53b6ac91de2fc605c9dfd31931167faa18171}{\texttt{98a53b6}}) &
500 epochs, batch size 200, 200 hidden units, dropout 0.2, and five topic groups. Halve the learning rate every 125 epochs and activate group regularization after epoch 10. \\
\end{longtable}\endgroup

These three baselines use $K=12$, Adam (learning rate 0.002), and
the fixed document embeddings from Section~\ref{sec:S1}.
EnCOT and NeuroMax initialize word embeddings with 200-dimensional
GloVe 6B on English text (fixed hash-based draws for missing terms)
and 200-dimensional PCA projections of frozen multilingual word
embeddings on Chinese text. FASTopic learns its word embeddings.
Full parameter settings are recorded in the run specifications.

Checks of the saved 200-epoch $K=8,12$ outputs verify vocabulary
alignment, decoder and membership replay, kNNTM distances and GloCOM
contexts; signed decoder weights are preserved for descriptor ranking.
The added runs use the same implementation. Table~\ref{tab:S_budget}
compares fixed training budgets. Losses average epochs 161--200 and
361--400 over five seeds; all recorded losses are finite.

\begingroup\fontsize{8.8}{10.4}\selectfont\setlength{\tabcolsep}{4pt}\renewcommand{\arraystretch}{1.08}
\begin{longtable}{@{}lccccccc@{}}
\caption{Neural budget check: means over five final-model seeds.}\label{tab:S_budget}\\
\toprule
$K$ & Model & NPMI 200 & NPMI 400 & $C_v$ 200 & $C_v$ 400 & Loss 200 & Loss 400 \\
\midrule\endfirsthead
\multicolumn{8}{l}{\small Table \thetable\ continued}\\
\toprule
$K$ & Model & NPMI 200 & NPMI 400 & $C_v$ 200 & $C_v$ 400 & Loss 200 & Loss 400 \\
\midrule\endhead
\midrule\multicolumn{8}{r}{\scriptsize Continued on next page}\\\endfoot
\bottomrule\endlastfoot
\addlinespace[3pt]\multicolumn{8}{@{}l}{\textit{Transport-grievance}}\\*[2pt]
8 & kNNTM & $-0.2658$ & $-0.3297$ & $0.3975$ & $0.3853$ & $185.04$ & $180.41$ \\
8 & GloCOM & $-0.1993$ & $-0.4708$ & $0.4038$ & $0.4129$ & $1069.08$ & $1033.06$ \\
10 & kNNTM & $-0.2597$ & $-0.3365$ & $0.3976$ & $0.3905$ & $183.49$ & $179.09$ \\
10 & GloCOM & $-0.3062$ & $-0.5391$ & $0.4045$ & $0.4040$ & $1057.31$ & $1015.51$ \\
12 & kNNTM & $-0.2759$ & $-0.3678$ & $0.3925$ & $0.3931$ & $181.92$ & $177.11$ \\
12 & GloCOM & $-0.3284$ & $-0.5583$ & $0.4043$ & $0.4051$ & $1054.21$ & $1007.24$ \\
\addlinespace[3pt]\multicolumn{8}{@{}l}{\textit{Chinese transport}}\\*[2pt]
8 & kNNTM & $-0.0290$ & $-0.0554$ & $0.5246$ & $0.5140$ & $304.13$ & $302.92$ \\
8 & GloCOM & $-0.4252$ & $-0.4977$ & $0.4443$ & $0.4849$ & $4970.14$ & $4924.52$ \\
10 & kNNTM & $0.0124$ & $0.0092$ & $0.5654$ & $0.5729$ & $300.59$ & $299.43$ \\
10 & GloCOM & $-0.4210$ & $-0.6115$ & $0.4852$ & $0.4951$ & $4951.70$ & $4894.86$ \\
12 & kNNTM & $-0.0250$ & $-0.0610$ & $0.5510$ & $0.5162$ & $298.74$ & $296.83$ \\
12 & GloCOM & $-0.4619$ & $-0.6355$ & $0.4984$ & $0.4485$ & $4937.13$ & $4880.43$ \\
\end{longtable}\endgroup

\section{Additional benchmark and policy comparisons}\label{sec:S_benchmarks}
Tables~\ref{tab:S_benchmark_primary} and~\ref{tab:S_benchmark_chinese}
report the benchmark grid at $K=8,10$; $K=12$ is in the main text.
Coherence and TD are mean $\pm$ sample SD over five final fits;
stability averages their ten optimally matched seed pairs.
Borrowing uses mask 3711. Comparisons are within each corpus.

\begingroup\fontsize{8.8}{10.4}\selectfont\setlength{\tabcolsep}{4pt}\renewcommand{\arraystretch}{1.08}
\begin{longtable}{@{}lcccc@{}}
\caption{Transport-grievance: additional benchmark comparisons.}\label{tab:S_benchmark_primary}\\
\toprule
Method & NPMI & $C_v$ & TD & Stability \\
\midrule\endfirsthead
\multicolumn{5}{l}{\small Table \thetable\ continued}\\
\toprule
Method & NPMI & $C_v$ & TD & Stability \\
\midrule\endhead
\midrule\multicolumn{5}{r}{\scriptsize Continued on next page}\\\endfoot
\bottomrule\endlastfoot
\addlinespace[3pt]\multicolumn{5}{@{}l}{\textit{$K=8$}}\\*[2pt]
NMF & $0.0686\pm 0.0166$ & $0.5060\pm 0.0259$ & $0.7800\pm 0.0068$ & $0.7099$ \\
Similarity sharing & $0.0527\pm 0.0046$ & $0.5138\pm 0.0116$ & $0.8000\pm 0.0153$ & $0.7566$ \\
BTM & $0.0393\pm 0.0211$ & $0.4216\pm 0.0267$ & $0.5525\pm 0.0285$ & $0.6068$ \\
kNNTM & $-0.3297\pm 0.0303$ & $0.3853\pm 0.0306$ & $1.0000\pm 0.0000$ & $0.2126$ \\
GloCOM & $-0.4708\pm 0.1115$ & $0.4129\pm 0.0183$ & $0.9825\pm 0.0068$ & $0.3450$ \\
\textbf{PEBR} & $0.0683\pm 0.0173$ & $0.5116\pm 0.0141$ & $0.8100\pm 0.0137$ & $0.8108$ \\
\addlinespace[3pt]\multicolumn{5}{@{}l}{\textit{$K=10$}}\\*[2pt]
NMF & $0.0606\pm 0.0099$ & $0.5102\pm 0.0081$ & $0.7700\pm 0.0141$ & $0.7149$ \\
Similarity sharing & $0.0457\pm 0.0000$ & $0.5103\pm 0.0000$ & $0.7500\pm 0.0000$ & $1.0000$ \\
BTM & $0.0365\pm 0.0166$ & $0.4325\pm 0.0188$ & $0.5340\pm 0.0230$ & $0.5349$ \\
kNNTM & $-0.3365\pm 0.0966$ & $0.3905\pm 0.0371$ & $1.0000\pm 0.0000$ & $0.1869$ \\
GloCOM & $-0.5391\pm 0.0249$ & $0.4040\pm 0.0077$ & $0.9960\pm 0.0055$ & $0.4273$ \\
\textbf{PEBR} & $0.0695\pm 0.0001$ & $0.5262\pm 0.0004$ & $0.7980\pm 0.0045$ & $0.8508$ \\
\end{longtable}\endgroup

\begingroup\fontsize{8.8}{10.4}\selectfont\setlength{\tabcolsep}{4pt}\renewcommand{\arraystretch}{1.08}
\begin{longtable}{@{}lcccc@{}}
\caption{Chinese transport: additional benchmark comparisons.}\label{tab:S_benchmark_chinese}\\
\toprule
Method & NPMI & $C_v$ & TD & Stability \\
\midrule\endfirsthead
\multicolumn{5}{l}{\small Table \thetable\ continued}\\
\toprule
Method & NPMI & $C_v$ & TD & Stability \\
\midrule\endhead
\midrule\multicolumn{5}{r}{\scriptsize Continued on next page}\\\endfoot
\bottomrule\endlastfoot
\addlinespace[3pt]\multicolumn{5}{@{}l}{\textit{$K=8$}}\\*[2pt]
NMF & $0.1757\pm 0.0326$ & $0.6205\pm 0.0255$ & $0.8025\pm 0.0256$ & $0.6906$ \\
Similarity sharing & $0.2251\pm 0.0181$ & $0.6491\pm 0.0117$ & $0.8225\pm 0.0056$ & $0.8996$ \\
BTM & $0.0646\pm 0.0163$ & $0.4679\pm 0.0210$ & $0.5000\pm 0.0153$ & $0.6062$ \\
kNNTM & $-0.0554\pm 0.1215$ & $0.5140\pm 0.0809$ & $1.0000\pm 0.0000$ & $0.2616$ \\
GloCOM & $-0.4977\pm 0.1133$ & $0.4849\pm 0.0505$ & $1.0000\pm 0.0000$ & $0.1063$ \\
\textbf{PEBR} & $0.2134\pm 0.0278$ & $0.6511\pm 0.0225$ & $0.8350\pm 0.0105$ & $0.7631$ \\
\addlinespace[3pt]\multicolumn{5}{@{}l}{\textit{$K=10$}}\\*[2pt]
NMF & $0.2016\pm 0.0268$ & $0.6474\pm 0.0296$ & $0.7960\pm 0.0207$ & $0.7084$ \\
Similarity sharing & $0.2145\pm 0.0279$ & $0.6551\pm 0.0262$ & $0.8240\pm 0.0134$ & $0.7215$ \\
BTM & $0.0724\pm 0.0210$ & $0.4790\pm 0.0295$ & $0.4840\pm 0.0404$ & $0.5489$ \\
kNNTM & $0.0092\pm 0.1074$ & $0.5729\pm 0.0404$ & $1.0000\pm 0.0000$ & $0.3116$ \\
GloCOM & $-0.6115\pm 0.0593$ & $0.4951\pm 0.0409$ & $1.0000\pm 0.0000$ & $0.1489$ \\
\textbf{PEBR} & $0.2370\pm 0.0170$ & $0.6795\pm 0.0182$ & $0.8160\pm 0.0114$ & $0.7367$ \\
\end{longtable}\endgroup

Table~\ref{tab:S_external_policies} complements the main primary-corpus
policy table with the external matched-amount, prefix and LOO controls,
using the same fixed mask and five final fits.

\begingroup\fontsize{8.8}{10.4}\selectfont\setlength{\tabcolsep}{4pt}\renewcommand{\arraystretch}{1.08}
\begin{longtable}{@{}lcccc@{}}
\caption{Chinese external borrowing-policy comparison at $K=12$.}\label{tab:S_external_policies}\\
\toprule
Policy & NPMI & $C_v$ & TD & Stability \\
\midrule\endfirsthead
\multicolumn{5}{l}{\small Table \thetable\ continued}\\
\toprule
Policy & NPMI & $C_v$ & TD & Stability \\
\midrule\endhead
\midrule\multicolumn{5}{r}{\scriptsize Continued on next page}\\\endfoot
\bottomrule\endlastfoot
Matched-amount sharing & $0.2260\pm 0.0183$ & $0.6700\pm 0.0187$ & $0.8067\pm 0.0181$ & $0.7786$ \\
Same-score prefix & $0.2295\pm 0.0116$ & $0.6826\pm 0.0091$ & $0.7983\pm 0.0070$ & $0.8537$ \\
Full-pool LOO & $0.2551\pm 0.0053$ & $0.7030\pm 0.0108$ & $0.7933\pm 0.0171$ & $0.8030$ \\
\textbf{PEBR} & $0.2435\pm 0.0062$ & $0.6881\pm 0.0106$ & $0.7900\pm 0.0137$ & $0.7536$ \\
\end{longtable}\endgroup

\textbf{REALM-inspired control (main Table III).}
Fit one retriever per evaluation fold using receivers outside that fold.
For each training receiver, its candidate pool and NMF reference exclude
both the evaluation fold and its own fold. A donor's logit is
$b_0+b_1s$ for cosine similarity $s$, with null logit zero.
Fit $\mathbf b=(b_0,b_1)$ by minimizing mean negative hidden-token
log marginal likelihood across training views, with penalty
$10^{-3}\|\mathbf b\|_2^2/2$.
At evaluation, average the per-view softmax probabilities for each donor
and null across all 20 views, assigning zero to unavailable donors.
Choose the largest mean, with ties favoring null and then source order.

\subsection{PEBR with ProdLDA}
\label{sec:S_prodlda}

We reused the PEBR and Matched-amount sharing actions from
masking seed 3711 and used a PyTorch reimplementation of
ProdLDA
(\href{https://openreview.net/forum?id=BybtVK9lg}
{Srivastava and Sutton, ICLR 2017}).
All fits used $K=12$, seeds 0--4, 400 epochs, Adam with
learning rate 0.002, batch size 128, two hidden layers
of 100 units each, and dropout 0.2.
Coherence was evaluated using the top ten words per topic
and the original text of each corpus.

Primary-corpus coherence differences are reported in the
main text. Table~\ref{tab:S_prodlda} reports Chinese-corpus
differences as PEBR minus control, using mean $\pm$ sample SD
across five paired training seeds. Parentheses count seeds
with positive differences.

\begin{table}[H]
\centering
\small
\caption{ProdLDA coherence differences on Chinese transport.}
\label{tab:S_prodlda}
\begin{tabular}{@{}lcc@{}}
\toprule
Comparison & $\Delta\mathrm{NPMI}$ & $\Delta C_v$ \\
\midrule
PEBR minus no borrowing
  & $+0.0733\pm0.1019$ (4/5)
  & $+0.0502\pm0.0495$ (4/5) \\
PEBR minus Matched-amount sharing
  & $-0.0220\pm0.1108$ (2/5)
  & $-0.0233\pm0.0607$ (1/5) \\
\bottomrule
\end{tabular}
\end{table}

PEBR's mean TD was slightly lower than both controls on
both corpora. Stability was highest for PEBR on the primary
corpus and for Matched-amount sharing on Chinese transport.

\section{Evidence-selection checks}\label{sec:S_selection}
Tables~\ref{tab:S_repeat_primary} and~\ref{tab:S_repeat_chinese}
report PEBR minus each control across four fresh masking realizations.
Five seed-paired final-fit differences are averaged within each
realization; mean and sample SD then summarize these four effects.
\emph{Positive} counts realizations with an effect above zero.
The primary $K=12$ results are already in the main text.

\begingroup\fontsize{8.8}{10.4}\selectfont\setlength{\tabcolsep}{4pt}\renewcommand{\arraystretch}{1.08}
\begin{longtable}{@{}lcccc@{}}
\caption{Transport-grievance: paired coherence effects across four selection repeats.}\label{tab:S_repeat_primary}\\
\toprule
Comparator & $\Delta$NPMI & Positive & $\Delta C_v$ & Positive \\
\midrule\endfirsthead
\multicolumn{5}{l}{\small Table \thetable\ continued}\\
\toprule
Comparator & $\Delta$NPMI & Positive & $\Delta C_v$ & Positive \\
\midrule\endhead
\midrule\multicolumn{5}{r}{\scriptsize Continued on next page}\\\endfoot
\bottomrule\endlastfoot
\addlinespace[3pt]\multicolumn{5}{@{}l}{\textit{$K=8$}}\\*[2pt]
NMF & $-0.0018\pm 0.0169$ & 1/4 & $+0.0048\pm 0.0142$ & 3/4 \\
Similarity sharing & $+0.0141\pm 0.0169$ & 3/4 & $-0.0030\pm 0.0142$ & 1/4 \\
Matched-amount sharing & $+0.0078\pm 0.0136$ & 3/4 & $-0.0002\pm 0.0157$ & 3/4 \\
Same-score prefix & $-0.0167\pm 0.0169$ & 1/4 & $-0.0267\pm 0.0163$ & 0/4 \\
Full-pool LOO & $+0.0015\pm 0.0081$ & 2/4 & $-0.0067\pm 0.0071$ & 1/4 \\
\addlinespace[3pt]\multicolumn{5}{@{}l}{\textit{$K=10$}}\\*[2pt]
NMF & $+0.0039\pm 0.0069$ & 2/4 & $+0.0132\pm 0.0066$ & 4/4 \\
Similarity sharing & $+0.0188\pm 0.0069$ & 4/4 & $+0.0131\pm 0.0066$ & 4/4 \\
Matched-amount sharing & $+0.0208\pm 0.0062$ & 4/4 & $+0.0169\pm 0.0064$ & 4/4 \\
Same-score prefix & $-0.0054\pm 0.0105$ & 1/4 & $-0.0151\pm 0.0110$ & 0/4 \\
Full-pool LOO & $+0.0029\pm 0.0222$ & 3/4 & $+0.0011\pm 0.0188$ & 2/4 \\
\end{longtable}\endgroup

\begingroup\fontsize{8.8}{10.4}\selectfont\setlength{\tabcolsep}{4pt}\renewcommand{\arraystretch}{1.08}
\begin{longtable}{@{}lcccc@{}}
\caption{Chinese transport: paired coherence effects across four selection repeats.}\label{tab:S_repeat_chinese}\\
\toprule
Comparator & $\Delta$NPMI & Positive & $\Delta C_v$ & Positive \\
\midrule\endfirsthead
\multicolumn{5}{l}{\small Table \thetable\ continued}\\
\toprule
Comparator & $\Delta$NPMI & Positive & $\Delta C_v$ & Positive \\
\midrule\endhead
\midrule\multicolumn{5}{r}{\scriptsize Continued on next page}\\\endfoot
\bottomrule\endlastfoot
\addlinespace[3pt]\multicolumn{5}{@{}l}{\textit{$K=8$}}\\*[2pt]
NMF & $+0.0222\pm 0.0107$ & 4/4 & $+0.0163\pm 0.0102$ & 4/4 \\
Similarity sharing & $-0.0259\pm 0.0102$ & 0/4 & $-0.0093\pm 0.0099$ & 1/4 \\
Matched-amount sharing & $-0.0041\pm 0.0138$ & 2/4 & $-0.0002\pm 0.0174$ & 2/4 \\
Same-score prefix & $-0.0003\pm 0.0080$ & 2/4 & $+0.0029\pm 0.0082$ & 2/4 \\
Full-pool LOO & $-0.0159\pm 0.0161$ & 0/4 & $-0.0140\pm 0.0150$ & 1/4 \\
\addlinespace[3pt]\multicolumn{5}{@{}l}{\textit{$K=10$}}\\*[2pt]
NMF & $+0.0193\pm 0.0109$ & 4/4 & $+0.0187\pm 0.0089$ & 4/4 \\
Similarity sharing & $+0.0118\pm 0.0076$ & 4/4 & $+0.0159\pm 0.0058$ & 4/4 \\
Matched-amount sharing & $+0.0072\pm 0.0164$ & 2/4 & $+0.0119\pm 0.0178$ & 3/4 \\
Same-score prefix & $+0.0046\pm 0.0107$ & 3/4 & $+0.0059\pm 0.0091$ & 3/4 \\
Full-pool LOO & $-0.0109\pm 0.0092$ & 1/4 & $-0.0077\pm 0.0111$ & 1/4 \\
\addlinespace[3pt]\multicolumn{5}{@{}l}{\textit{$K=12$}}\\*[2pt]
NMF & $+0.0058\pm 0.0133$ & 2/4 & $+0.0067\pm 0.0155$ & 2/4 \\
Similarity sharing & $-0.0013\pm 0.0131$ & 2/4 & $-0.0006\pm 0.0154$ & 2/4 \\
Matched-amount sharing & $+0.0002\pm 0.0167$ & 2/4 & $+0.0002\pm 0.0183$ & 2/4 \\
Same-score prefix & $+0.0083\pm 0.0133$ & 3/4 & $+0.0077\pm 0.0155$ & 3/4 \\
Full-pool LOO & $-0.0145\pm 0.0149$ & 1/4 & $-0.0181\pm 0.0160$ & 1/4 \\
\end{longtable}\endgroup

The primary reference/fold checks at $K=12$ vary one axis while holding
mask 3711 fixed. Changed folds rebuild both predictive references
and donor eligibility. Table~\ref{tab:S_reference} averages five paired
final fits per setting; M denotes matched sharing and P the same-score prefix.

\begingroup\fontsize{8.8}{10.4}\selectfont\setlength{\tabcolsep}{4pt}\renewcommand{\arraystretch}{1.08}
\begin{longtable}{@{}lcccc@{}}
\caption{Primary reference and fold sensitivity at $K=12$: PEBR-minus-control effects.}\label{tab:S_reference}\\
\toprule
Setting & $\Delta$NPMI M & $\Delta C_v$ M & $\Delta$NPMI P & $\Delta C_v$ P \\
\midrule\endfirsthead
\multicolumn{5}{l}{\small Table \thetable\ continued}\\
\toprule
Setting & $\Delta$NPMI M & $\Delta C_v$ M & $\Delta$NPMI P & $\Delta C_v$ P \\
\midrule\endhead
\midrule\multicolumn{5}{r}{\scriptsize Continued on next page}\\\endfoot
\bottomrule\endlastfoot
Default & $+0.0436$ & $+0.0543$ & $+0.0063$ & $+0.0122$ \\
Reference seed 1 & $+0.0412$ & $+0.0273$ & $+0.0076$ & $+0.0107$ \\
Reference seed 2 & $+0.0693$ & $+0.0717$ & $+0.0019$ & $+0.0199$ \\
Fold seed 3710 & $+0.0401$ & $+0.0374$ & $+0.0197$ & $+0.0130$ \\
Fold seed 4710 & $+0.0080$ & $+0.0094$ & $+0.0255$ & $+0.0226$ \\
\end{longtable}\endgroup

\section{Additional primary-corpus component results}\label{sec:S_components}
Table~\ref{tab:S_components} extends the main $K=12$ component comparison
to $K=8,10$, using the same four variants. Entries are mean $\pm$ sample
SD across four selection-repeat means, each averaging five final fits.
The full primary parameter sweep is already reported in the main text.

\begingroup\fontsize{8.8}{10.4}\selectfont\setlength{\tabcolsep}{4pt}\renewcommand{\arraystretch}{1.08}
\begin{longtable}{@{}lccc@{}}
\caption{Primary-corpus component comparisons at additional topic counts.}\label{tab:S_components}\\
\toprule
Variant & NPMI & $C_v$ & TD \\
\midrule\endfirsthead
\multicolumn{4}{l}{\small Table \thetable\ continued}\\
\toprule
Variant & NPMI & $C_v$ & TD \\
\midrule\endhead
\midrule\multicolumn{4}{r}{\scriptsize Continued on next page}\\\endfoot
\bottomrule\endlastfoot
\addlinespace[3pt]\multicolumn{4}{@{}l}{\textit{$K=8$}}\\*[2pt]
\textbf{PEBR} & $0.0668\pm 0.0169$ & $0.5108\pm 0.0142$ & $0.8081\pm 0.0143$ \\
Without visible-word loss term & $0.0707\pm 0.0070$ & $0.5193\pm 0.0123$ & $0.7988\pm 0.0085$ \\
Without downside penalty & $0.0693\pm 0.0148$ & $0.5145\pm 0.0134$ & $0.8125\pm 0.0134$ \\
Individual-donor scoring & $0.0590\pm 0.0196$ & $0.5049\pm 0.0198$ & $0.8131\pm 0.0172$ \\
Single-view selection & $0.0704\pm 0.0076$ & $0.5255\pm 0.0066$ & $0.8162\pm 0.0183$ \\
\addlinespace[3pt]\multicolumn{4}{@{}l}{\textit{$K=10$}}\\*[2pt]
\textbf{PEBR} & $0.0645\pm 0.0069$ & $0.5234\pm 0.0066$ & $0.7895\pm 0.0203$ \\
Without visible-word loss term & $0.0609\pm 0.0211$ & $0.5232\pm 0.0194$ & $0.8030\pm 0.0118$ \\
Without downside penalty & $0.0657\pm 0.0165$ & $0.5222\pm 0.0154$ & $0.7850\pm 0.0101$ \\
Individual-donor scoring & $0.0713\pm 0.0087$ & $0.5313\pm 0.0092$ & $0.7865\pm 0.0136$ \\
Single-view selection & $0.0531\pm 0.0146$ & $0.5144\pm 0.0194$ & $0.7990\pm 0.0012$ \\
\end{longtable}\endgroup

\section{Protected-word gains and losses on the primary corpus}
\label{sec:S_protected}

Before retrieval, we held out 20\% of each receiver's retained word
types (rounded up), removing all occurrences from queries and selection
inputs. Selection used the remaining counts and token shares, with
donors retaining their original words. The same fold-excluded predictor
scored held-out tokens after actions were fixed.

Post gain $g$ is the mean protected-token log-probability ratio versus
no borrowing (nats per token). \emph{Posts with loss} counts gains below
$-10^{-10}$, and mean loss averages $\max(0,-g)$ over all eligible posts.
Table~\ref{tab:S_protected_primary} gives mean $\pm$ sample SD across
outer seeds 3712, 4712, 5712, and 6712, with the same 615 eligible posts
per seed and inner masking seed 2711.

\begingroup\fontsize{8.8}{10.4}\selectfont\setlength{\tabcolsep}{4pt}\renewcommand{\arraystretch}{1.08}
\begin{longtable}{@{}lccc@{}}
\caption{Primary protected-word outcomes across four fresh holdouts.}\label{tab:S_protected_primary}\\
\toprule
Policy & Mean gain & Posts with loss (\%) & Mean loss \\
\midrule\endfirsthead
\multicolumn{4}{l}{\small Table \thetable\ continued}\\
\toprule
Policy & Mean gain & Posts with loss (\%) & Mean loss \\
\midrule\endhead
\midrule\multicolumn{4}{r}{\scriptsize Continued on next page}\\\endfoot
\bottomrule\endlastfoot
\addlinespace[3pt]\multicolumn{4}{@{}l}{\textit{$K=8$}}\\*[2pt]
Similarity sharing & $0.0427\pm 0.0060$ & $42.11\pm 1.19$ & $0.0384\pm 0.0015$ \\
Matched-amount sharing & $0.0287\pm 0.0055$ & $40.49\pm 2.34$ & $0.0416\pm 0.0030$ \\
Same-score prefix & $0.0358\pm 0.0060$ & $31.63\pm 2.02$ & $0.0259\pm 0.0012$ \\
Full-pool LOO & $0.0204\pm 0.0093$ & $44.02\pm 2.20$ & $0.0410\pm 0.0044$ \\
Without visible-word loss term & $0.0280\pm 0.0096$ & $41.95\pm 1.72$ & $0.0415\pm 0.0039$ \\
Without downside penalty & $0.0299\pm 0.0090$ & $42.03\pm 1.79$ & $0.0383\pm 0.0036$ \\
\textbf{PEBR} & $0.0295\pm 0.0092$ & $41.38\pm 2.26$ & $0.0364\pm 0.0040$ \\
\addlinespace[3pt]\multicolumn{4}{@{}l}{\textit{$K=10$}}\\*[2pt]
Similarity sharing & $0.0550\pm 0.0109$ & $42.03\pm 1.38$ & $0.0408\pm 0.0016$ \\
Matched-amount sharing & $0.0393\pm 0.0067$ & $41.10\pm 1.76$ & $0.0421\pm 0.0016$ \\
Same-score prefix & $0.0438\pm 0.0129$ & $33.13\pm 3.11$ & $0.0296\pm 0.0034$ \\
Full-pool LOO & $0.0368\pm 0.0151$ & $42.32\pm 3.70$ & $0.0403\pm 0.0056$ \\
Without visible-word loss term & $0.0365\pm 0.0114$ & $41.63\pm 1.66$ & $0.0438\pm 0.0028$ \\
Without downside penalty & $0.0389\pm 0.0119$ & $41.46\pm 2.33$ & $0.0397\pm 0.0024$ \\
\textbf{PEBR} & $0.0377\pm 0.0085$ & $40.93\pm 1.93$ & $0.0380\pm 0.0008$ \\
\addlinespace[3pt]\multicolumn{4}{@{}l}{\textit{$K=12$}}\\*[2pt]
Similarity sharing & $0.0715\pm 0.0105$ & $40.93\pm 1.87$ & $0.0420\pm 0.0019$ \\
Matched-amount sharing & $0.0531\pm 0.0071$ & $41.91\pm 3.09$ & $0.0440\pm 0.0009$ \\
Same-score prefix & $0.0540\pm 0.0209$ & $33.62\pm 4.50$ & $0.0327\pm 0.0039$ \\
Full-pool LOO & $0.0403\pm 0.0146$ & $43.17\pm 3.24$ & $0.0417\pm 0.0031$ \\
Without visible-word loss term & $0.0402\pm 0.0108$ & $42.76\pm 2.33$ & $0.0487\pm 0.0029$ \\
Without downside penalty & $0.0453\pm 0.0076$ & $41.79\pm 2.17$ & $0.0425\pm 0.0029$ \\
\textbf{PEBR} & $0.0444\pm 0.0078$ & $41.02\pm 2.04$ & $0.0410\pm 0.0033$ \\
\end{longtable}\endgroup

At $K=12$, retaining either loss term reduces loss frequency and mean
loss relative to its removal in every fresh holdout. Ordinary similarity
sharing has higher mean protected-word gain; prediction under this
fixed reference and final topic coherence are distinct assessments.

\section{Primary sampling and transportation records}\label{sec:S_transport}
\subsection{Sampling records}
\label{subsec:S_sampling_records}
Five family-aware ladders contain nested samples of 100, 200, 400 and
600 posts. Document-frequency filtering is repeated within each sample;
all retained sizes equal their nominal sizes. References and donors
stay within the sample; coherence uses the full original primary
corpus. Table~\ref{tab:S_sampling} gives vocabulary sizes.
Each figure point averages five ladder effects, each averaging five
seed-paired differences from NMF; error bars are SDs across ladders.

\begingroup\fontsize{8.8}{10.4}\selectfont\setlength{\tabcolsep}{4pt}\renewcommand{\arraystretch}{1.08}
\begin{longtable}{@{}lcccc@{}}
\caption{Primary sample vocabulary sizes.}\label{tab:S_sampling}\\
\toprule
Ladder & 100 posts & 200 posts & 400 posts & 600 posts \\
\midrule\endfirsthead
\multicolumn{5}{l}{\small Table \thetable\ continued}\\
\toprule
Ladder & 100 posts & 200 posts & 400 posts & 600 posts \\
\midrule\endhead
\midrule\multicolumn{5}{r}{\scriptsize Continued on next page}\\\endfoot
\bottomrule\endlastfoot
0 & 253 & 521 & 930 & 1257 \\
1 & 244 & 492 & 901 & 1258 \\
2 & 259 & 498 & 883 & 1260 \\
3 & 249 & 485 & 899 & 1270 \\
4 & 273 & 514 & 943 & 1269 \\
\end{longtable}\endgroup

\subsection{Interstate bus-service topic record}
\label{subsec:S_bus_topic}
Table~\ref{tab:S_topics} reports the topic associated with the
bus-service request (row~14), using final-topic mask 3711 at $K=12$.
For each method and fit, the largest original-post contribution
$\theta_{ik}$ selects the topic, with lowest-index ties.
Unedited seed-0 top-ten words are shown; parentheses count their
recurrence in the selected topic across five fits.

\begin{table}[H]\centering\begingroup\fontsize{8.8}{10.4}\selectfont\setlength{\tabcolsep}{4pt}\renewcommand{\arraystretch}{1.10}\caption{Topic descriptors and five-fit word recurrence for the interstate bus-service request.}\label{tab:S_topics}\begin{tabularx}{\linewidth}{@{}p{0.18\linewidth}*{3}{>{\raggedright\arraybackslash}X}@{}}\toprule Anchor and excerpt & NMF & Similarity sharing & PEBR \\\midrule
\textbf{Interstate bus-service requests}\par Row 14\par\emph{[...] approve interstate Agreement KSRTC and Apsrtc [...]} & buses (5), kindly (5), bangalore (5), sir (5), ksrtc (5), passenger (5), service (2), facing (5), problems (4), apsrtc (5) & bangalore (5), buses (5), trains (2), ksrtc (5), service (5), kindly (5), sir (5), hubli (2), apsrtc (4), karnataka (2) & buses (5), kindly (5), bangalore (5), ksrtc (5), sir (5), service (2), facing (4), lot (2), apsrtc (4), problems (4) \\[5pt]
\bottomrule\end{tabularx}\endgroup\end{table}

\subsection{Evidence-decision cases and donors}
\label{subsec:S_evidence_cases}

Table~\ref{tab:S_protected_cases} shows three cases at $K=12$
from protected holdout~3712. The cab and train cases were fixed
in advance. We chose the toll case after inspecting outcomes to
illustrate a loss. Source rows are zero-based.

Contributing donors are selected donors available at transfer.
Matched-amount sharing matches their count and combined weight.
Protected-word gain is the fixed predictor's change in mean log
probability on held-out words relative to no borrowing, in nats
per token. Section~\ref{sec:S_protected} gives the holdout
protocol and aggregate results.

\begin{table}[H]
\centering
\begingroup
\fontsize{8.5}{10}\selectfont
\setlength{\tabcolsep}{2pt}
\renewcommand{\arraystretch}{1.2}
\caption{Borrowing decisions and protected-word gains.}
\label{tab:S_protected_cases}

\begin{tabularx}{\linewidth}
{@{}>{\raggedright\arraybackslash}Xcccccc@{}}
\toprule
\textbf{Original excerpt and source row}
& \multicolumn{3}{c}{\textbf{PEBR transfer}}
& \multicolumn{3}{c}{\textbf{Protected-word gain}} \\
\cmidrule(lr){2-4}\cmidrule(lr){5-7}
& \shortstack{Selected\\donors}
& \shortstack{Contributing\\donors}
& \shortstack{Donor\\weight (\%)}
& \shortstack{Similarity\\sharing}
& \shortstack{Matched-amount\\sharing}
& \textbf{PEBR} \\
\midrule

\textbf{Cab payment demand (row 271)}\par
\emph{[...] the driver asked for more fare [...]}
& $1$
& $1$
& $33.3$
& $+0.0071$
& $-0.0566$
& $+0.0180$ \\

\addlinespace[5pt]
\textbf{Train delay (row 357)}\par
\emph{[...] we are running 2 hours 15 mins late [...]}
& $3$
& $1$
& $11.1$
& $-0.0620$
& $-0.0098$
& $+0.0197$ \\

\addlinespace[5pt]
\textbf{Toll/payment complaint (row 5)}\par
\emph{[...] why I need to pay for toll from travelling to
Bangalore airport to my drop location}
& $3$
& $2$
& $22.2$
& $-0.0722$
& $-0.0203$
& $-0.0304$ \\

\bottomrule
\end{tabularx}
\endgroup
\end{table}

PEBR improved held-out word prediction in the cab and train cases,
while matched-amount sharing reduced it at the same transfer
quantities. In the toll case, PEBR incurred a larger loss than
the matched control.

In the cab audit, PEBR used donor~277 at weight 33.3\%.
In the train audit, matched-amount sharing used a report about
villages relying on the train (row~354), while PEBR used a report
of repeated lateness (row~426). The contributing donor had weight
11.1\% in each method. PEBR's other selected donors (rows~334
and~335) were unavailable at transfer, so their shares stayed with
the receiver. In the toll audit, donors~46 and~84 contributed;
donor~70 was unavailable. Original donor excerpts are retained
in the accompanying archived case records.

\subsection{Parking and coach air-conditioning case records}
\label{subsec:S_grouping_review}

We assessed these cases after unsupervised fitting on the primary
corpus at $K=12$. Parking covers prohibited on-street parking or
parking that impedes road users (IDs~8, 203, 471, 584, 596, and~629).
Coach air conditioning covers unavailable or ineffective cooling
(IDs~72, 363, 434, 437, 561, and~578). IDs are zero-based source rows.
Released categories helped screen candidate pairs after fitting.

We reconstructed rankings from archived borrowing actions under the
original NMF settings and checked the topic descriptors and coherence
against saved results. Original posts with positive normalized topic
contribution were ranked in decreasing order, breaking ties by source
ID and retaining one report per near-duplicate group within each topic.
We checked all twelve topics. A fit qualified if at least two supporting reports appeared
in one topic within five or ten posts. These displays contained 60
and 120 distinct reports per fit, respectively. Table~\ref{tab:S_grouping_fits}
summarizes the five seeds per repeat. Unaugmented NMF's five fits
are counted once.

\begin{table}[H]
\centering
\caption{Qualifying fits by selection repeat and reading limit.}
\label{tab:S_grouping_fits}
\begingroup
\small
\setlength{\tabcolsep}{5pt}
\renewcommand{\arraystretch}{1.10}
\begin{tabularx}{\linewidth}{@{}>{\raggedright\arraybackslash}Xccccc@{}}
\toprule
\textbf{Method} & \textbf{Mask}
& \multicolumn{2}{c}{\textbf{Parking}}
& \multicolumn{2}{c}{\textbf{Coach air conditioning}} \\
\cmidrule(lr){3-4}\cmidrule(lr){5-6}
& & Five posts & Ten posts & Five posts & Ten posts \\
\midrule
NMF without borrowing & \textemdash & 0/5 & 1/5 & 2/5 & 5/5 \\
Matched-amount sharing & 3711 & 0/5 & 2/5 & 4/5 & 5/5 \\
Matched-amount sharing & 4711 & 0/5 & 5/5 & 0/5 & 5/5 \\
Matched-amount sharing & 5711 & 0/5 & 0/5 & 1/5 & 5/5 \\
Matched-amount sharing & 6711 & 0/5 & 3/5 & 3/5 & 4/5 \\
PEBR & 3711 & 1/5 & 5/5 & 5/5 & 5/5 \\
PEBR & 4711 & 3/5 & 4/5 & 4/5 & 5/5 \\
PEBR & 5711 & 2/5 & 4/5 & 2/5 & 5/5 \\
PEBR & 6711 & 3/5 & 3/5 & 4/5 & 5/5 \\
\bottomrule
\end{tabularx}
\endgroup
\end{table}

The illustrations were selected after inspecting outputs. In ascending
mask and seed order, we chose the first fit where PEBR displayed more
supporting reports within five than both controls and reached a second
report earlier in a single topic. This selected mask~3711, seed~3 for
parking and seed~0 for coach air conditioning. Controls used the same
seed and, for borrowing, the same mask. Parking displays post~596's
largest-contribution topic in each model. Coach air conditioning
uses the topic with the most supporting reports within five, with
lowest-topic-index ties.

For post~596, matched-amount sharing used donors~159, 281, and~400,
and PEBR used donors~175, 377, and~629. All six selected donors
contributed. Each donor had weight $1/9$, leaving $2/3$ on the
receiver before TF--IDF weighting. The archive supplies original
excerpts, weights, topic contributions, full five- and ten-post
lists, per-fit counts, and the selection and verification code.
It also records unsuccessful candidates and control advantages.
Restricting parking to explicit obstruction (IDs~8, 203, and~596)
yielded no qualifying fit for any method at either limit.

\section{Computation and numerical record}\label{sec:S_runtime}
Table~\ref{tab:S_runtime} measures one cold audited PEBR pipeline
per corpus at $K=12$, final seed 0. It includes encoder loading,
encoding, retrieval, five reference fits, selection, transfer,
final NMF and original-post inference. Topic evaluation and
post-run verification are outside the interval. The run uses
Windows, an Intel Family 6 Model 154 CPU, an NVIDIA GeForce RTX
3060 Laptop GPU, ONNX CUDA encoding and four CPU threads.
These single-run stage times do not estimate timing uncertainty.

\begingroup\fontsize{8.8}{10.4}\selectfont\setlength{\tabcolsep}{4pt}\renewcommand{\arraystretch}{1.08}
\begin{longtable}{@{}lcc@{}}
\caption{Recorded complete-pipeline time in seconds.}\label{tab:S_runtime}\\
\toprule
Stage & Transport-grievance & Chinese \\
\midrule\endfirsthead
\multicolumn{3}{l}{\small Table \thetable\ continued}\\
\toprule
Stage & Transport-grievance & Chinese \\
\midrule\endhead
\midrule\multicolumn{3}{r}{\scriptsize Continued on next page}\\\endfoot
\bottomrule\endlastfoot
Mask preparation & $2.82$ & $9.66$ \\
Audited encoder loading & $0.69$ & $3.47$ \\
Full and visible-query encoding & $5.40$ & $45.52$ \\
Candidate retrieval & $0.41$ & $4.50$ \\
Five predictive references & $2.02$ & $13.13$ \\
Selection and transfer & $12.04$ & $43.06$ \\
Final NMF and original-post inference & $0.25$ & $2.15$ \\
Complete audited pipeline & $23.61$ & $121.50$ \\
\end{longtable}\endgroup

The recorded environment uses Python 3.10.9, NumPy 1.26.4,
SciPy 1.13.1, scikit-learn 1.5.2, gensim 4.4.0,
PyTorch 2.7.0+cu128, ONNX Runtime GPU 1.22.0 and Jieba 0.42.1.
Accepted NMF fits satisfy their recorded stopping criteria.